\RequirePackage{fix-cm}

\documentclass[10pt,twocolumn,letterpaper]{article}

\usepackage[pagenumbers]{cvpr} %

\usepackage{multirow}
\usepackage{pifont}
\usepackage[T1,OT1]{fontenc}
\usepackage{tikz}
\usetikzlibrary{arrows.meta}
\newcommand{\cmark}{\ding{51}}
\newcommand{\xmark}{\ding{55}}

\usepackage{microtype}

\renewcommand{\paragraph}[1]{\vspace{.5em}\noindent\textbf{#1}\ }

\newcommand{\bench}{TwinTrial}

\usepackage{listings}
\usepackage{placeins}
\usepackage{pgfplots}
\pgfplotsset{compat=1.18}
\usepgfplotslibrary{groupplots}
\usetikzlibrary{calc}

\definecolor{cvprblue}{rgb}{0.21,0.49,0.74}
\usepackage[pagebackref,breaklinks,colorlinks,allcolors=cvprblue]{hyperref}

\def\confName{CVPR}
\def\confYear{2027}

\title{Correlation Is Not Agreement: Rethinking World Models as Robot Policy Evaluators}

\author{
Qin Zhao$^{1,2,*}$ \quad
Haobo Li$^{3,*}$ \quad
Yanhong Zeng$^{2,\dagger}$ \quad
Xinyang Wang$^{2}$ \\
Zeyu Lou$^{4}$ \quad
Yujun Shen$^{2}$ \quad
Bo Dai$^{5,\dagger}$ \\[0.2em]
\normalsize
$^1$Zhejiang University \quad
$^2$Ant Group \quad
$^3$Shanghai Jiao Tong University \\
\normalsize
$^4$Nanjing University \quad
$^5$The University of Hong Kong \\
\small
$^*$Equal contribution \quad $^\dagger$Corresponding authors
}

\begin{document}
\twocolumn[{%
\renewcommand\twocolumn[1][]{#1}%
\maketitle
\begin{center}
  \centering
  \includegraphics[width=\textwidth]{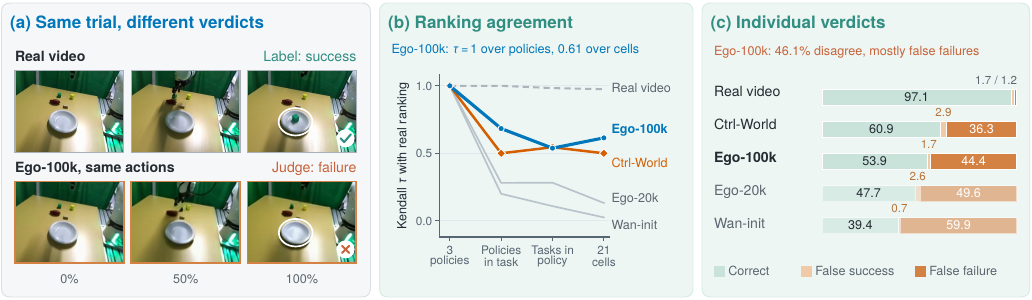}
  \captionof{figure}{\textbf{A world model can rank policies correctly while disagreeing with many individual verdicts.}
  Open-loop replay on our robot.
  (a)~A real trial of placing the green block in the white plate succeeds (\checkmark), but in its replay by Ego-100k (orange) the plate stays empty and the judge calls it a failure ($\times$).
  (b)~Kendall's $\tau$ between real and estimated success rates: four of five world models rank the three policies perfectly, but $\tau$ drops at finer levels, while the judge on real video stays near 1.
  (c)~Ego-100k disagrees with 46.1\% of real outcomes, almost all false failures, versus 2.9\% for the judge on real video.}
  \label{fig:teaser}
\end{center}%
\vspace{1em}
}]

\begin{abstract}
Action-conditioned world models are increasingly used to evaluate robot policies without real rollouts, and recent systems report near-perfect correlation between imagined and real success rates.
Yet prior work scores open-loop replay by video fidelity and closed-loop rollouts by aggregate correlation, leaving unclear whether individual verdicts agree with the real robot and which imagined rollouts can be trusted.
To answer these questions, we introduce \bench{}, a paired protocol on a Franka DROID setup. In \bench{}, both open-loop replay and closed-loop rollouts start from the initial frames of the same 419 real trials of three policies, and they are scored by one judge that is calibrated on real video (97.1\% agreement with human labels).
Moreover, to study what makes such an evaluator reliable, we design Ego-100k, a world model that is pretrained on egocentric human video and needs no camera calibration. Together with its controlled variants and Ctrl-World as an external reference, it allows us to separate the effects of human-video pretraining, post-training length, and real policy rollouts.
Based on \bench{} and these world models, we find that correlation is not agreement, as a world model can rank policies in the exact real order ($\tau{=}1$) while getting 46\% of its verdicts wrong and underestimating success rates by 43 points.
Even on measured motion, world models reproduce only 39--61\% of real verdicts. Almost all errors are real successes rendered as clean failures, which is contrary to the optimism reported in prior work. Similarly, in closed loop the agreement is only 48--52\%, well below the 71\% between repeated real trials.
We further show that human-video pretraining and longer post-training reduce these false failures, and that real policy rollouts improve agreement in the setting they come from.
Finally, single-rollout trust signals can catch degraded videos and hesitant verdicts, but they still miss the clean false failures on which the judge is most confident, so they must be validated against real outcomes for each world model.
\iftoggle{cvprfinal}{Code, model weights, and data are available at \url{https://github.com/robbyant-research/TwinTrial}.}{}
\end{abstract}    
\section{Introduction}
\label{sec:intro}
Generalist robot policies~\cite{pi0,fast,pi05} are improving faster than we can measure them.
Each real-world evaluation must be physically executed, reset, and judged by a person, so comparing a few checkpoints takes many robot-hours~\cite{roboarena}, and no reset reproduces the same initial state twice.
Physics simulators are reproducible, but every new scene needs hand-built assets and tuned parameters, and the remaining sim-to-real gap can reorder the policies being compared~\cite{simpler}.

Action-conditioned world models (ACWMs) offer a third option.
Specifically, a video generator trained to predict future observations from robot actions~\cite{unisim,irasim,cosmos,ge,ctrlworld,dreamdojo} can serve as an environment for a policy in closed loop, where the policy observes generated frames and emits actions, and the model renders their consequences from initial conditions that can be held fixed across policies.
Encouragingly, several recent systems report that such evaluations track real-world policy performance, with correlations to real success rates close to one~\cite{ctrlworld,worldeval,veoeval,dreamdojo,roboworld,gigaworld}.

However, this evidence does not yet show that such an evaluator can be trusted.
First, open-loop replay of executed actions is usually scored by video reconstruction quality, whereas closed-loop evaluation is scored by the correlation of aggregate success rates, so the two settings are never measured with the same yardstick~\cite{gigaworld,ctrlworld,roboworld}.
Moreover, the biases they report even point in opposite directions. With actions fixed in advance, world models appear optimistic and hallucinate completions that did not happen~\cite{dreamdojo,mirabench,dreamtrue}, whereas in closed loop Ctrl-World's success rates fall below the real ones in every policy--task pair it reports~\cite{ctrlworld}.
Finally, the usual summaries are too coarse to act on, since correlation covers only five to eight policies~\cite{dreamdojo,roboworld,veoeval}, models are selected by video fidelity, a poor proxy for action faithfulness~\cite{ewmbench,mirabench}, and nothing tells which rollouts to trust.

We therefore ask whether an ACWM's verdicts on a robot policy agree with the real robot, and when they can be trusted.
To this end, we introduce \bench{}, a paired protocol that treats the world model as a measuring instrument. Open-loop replay, whose real outcome is known, is used to calibrate the instrument, while closed-loop interaction uses it as a practitioner would.
In both settings, every imagined rollout is twinned with a real trial from the same initial condition and scored with the same agreement metrics against the same real outcomes. Moreover, every verdict is paired with the quality of its video, so that a wrong verdict can be traced to a degraded rollout.
On a Franka DROID setup~\cite{droid}, all rollouts start from the first frames of 419 real trials of three policies, and we add RoboArena~\cite{roboarena} episodes in open loop.

Beyond the protocol, it is equally unclear which design choices make an evaluator reliable.
Released checkpoints such as Ctrl-World~\cite{ctrlworld} cannot answer this question, because each was trained once with a fixed recipe. Meanwhile, models conditioned on visual renderings of the action~\cite{gigaworld,dreamtrue} need camera calibration, which DROID and RoboArena, the platforms with real evaluation data, do not provide (\cref{tab:acwm}).
We therefore design our own evaluator, Ego-100k, and treat its design choices as experimental variables. Specifically, it is pretrained on egocentric human video~\cite{ego4d,egodex}, conditioned on base-frame robot states without camera extrinsics, and post-trained on DROID for 100k steps, while three variants each change a single choice.
Although Ctrl-World, an external reference, agrees more often in open loop, Ego-100k keeps the most rollouts valid in closed loop, the setting in which a new policy is evaluated (14\% invalid, compared with 35--39\%), and separates successes from failures best.
Even so, nearly half of its verdicts are still wrong, which suggests that the errors we report are not those of a weak world model alone.

Our contributions and findings are:
\begin{itemize}
  \item \textbf{A paired evaluation protocol.} \bench{} scores open-loop and closed-loop evaluation against the same real outcomes and shows that correlation is not agreement. Even on measured motion, world models reproduce only 39--61\% of real verdicts, and they err almost only by rendering real successes as failures.
  \item \textbf{An extrinsics-free evaluator and a controlled analysis of its design.} We find that human-video pretraining and longer post-training raise open-loop agreement by reducing false failures, and that real policy rollouts improve agreement in the setting they come from. Paired video fidelity also orders the models as agreement does, but reference-free ratings do not.
  \item \textbf{Rollout-level trust auditing.} The validity and judge confidence of a single rollout catch errors that leave a visible trace, but they miss clean false failures, on which the judge is most confident. Therefore, such signals must be validated per world model.
\end{itemize}

\section{Related
work}
\label{sec:related}

\paragraph{Video-as-simulation.}
Early action-conditioned video models showed that robot interaction can be simulated from video~\cite{unisim,irasim,eveworld}, and large pretrained video generators now serve as their backbones~\cite{cosmos,cosmospredict25,cosmos3,ge,wan}.
Among them, Ctrl-World~\cite{ctrlworld} serves modern policies with multi-view generation and pose-conditioned memory retrieval.
GE-Sim~2.0~\cite{gesim2} and ProWorld~\cite{proworld} additionally predict the robot states the policy consumes, while RoboWorld~\cite{roboworld} and Uranus~\cite{uranus} make rollouts fast enough for large-scale evaluation.
To share one model across robots~\cite{worldline,rynnworldlatent}, recent work unifies the action interface through a common action vector~\cite{pelicansim} or visual renderings of the action~\cite{vap,oscar,dreamtrue}, and DreamDojo~\cite{dreamdojo} further pretrains on egocentric human video with latent actions.
In contrast, our model (\cref{tab:acwm}) combines egocentric pretraining with base-frame state conditioning, and thus needs no camera calibration.

\begin{table}[t]
  \centering
  \footnotesize
  \setlength{\tabcolsep}{1.8pt}
  \caption{Design choices of action-conditioned world models. \emph{Ego-Pretrain}: the reported recipe trains on egocentric human video (a generic video backbone does not count). \emph{Open/Closed}: replay of recorded actions / a policy acting on generated frames. \emph{Cond.}: action format fed to the model (EEF: end-effector state; Visual: rendered into the image). \emph{Calib.}: building the condition requires camera parameters. \emph{Multi-emb.}: adapted to several robots. ?: unclear from the paper.}
  \label{tab:acwm}
  \begin{tabular}{@{}l c c c l c c@{}}
    \toprule
    Method & Ego-Pretrain & Open & Closed & Cond. & Calib. & Multi-emb. \\
    \midrule
    Ctrl-World~\cite{ctrlworld}   & \xmark & \cmark & \cmark & EEF    & \xmark & \xmark \\
    DreamDojo~\cite{dreamdojo}    & \cmark & \cmark & ?      & Joint  & \xmark & \cmark \\
    RoboWorld~\cite{roboworld}    & \xmark & \cmark & \cmark & EEF    & \xmark & \xmark \\
    GigaWorld-1~\cite{gigaworld}  & \cmark & \cmark & \cmark & Visual & \cmark & \cmark \\
    GE-Sim 2.0~\cite{gesim2}      & \xmark & \cmark & \cmark & Visual & \cmark & \xmark \\
    DreamTrue~\cite{dreamtrue}    & \xmark & \cmark & \xmark & Visual & \cmark & \cmark \\
    OSCAR~\cite{oscar}            & \cmark & \cmark & ?      & Visual & \cmark & \cmark \\
    \midrule
    Ego-100k                      & \cmark & \cmark & \cmark & EEF    & \xmark & \cmark \\
    \bottomrule
  \end{tabular}
\end{table}

\paragraph{World models as policy evaluators.}
Real-world evaluation remains the reference standard, and RoboArena~\cite{roboarena} scales it through distributed pairwise comparisons, whereas SIMPLER~\cite{simpler} evaluates policies in matched simulation.
More recently, world-model evaluators replace the simulator with a learned video model~\cite{worldeval,worldgym,tseng2025scalable,dworldeval,iws,pilworld,veoeval,ctrlworld}, and several of them report strong correlation between predicted and real success rates~\cite{dreamdojo}, either in closed loop~\cite{roboworld,gigaworld,sc3eval,proworld} or by replaying recorded actions on RoboArena~\cite{oscar,skelam,hfwm}.
However, these works assess the two settings with different yardsticks, and even GigaWorld-1~\cite{gigaworld}, which covers both, folds outcome agreement and visual fidelity into a single score.
In contrast, we score both settings with the same metrics and report video quality separately. We also ask whether the evaluator can signal its own errors, which prior work studies via video-model uncertainty~\cite{c3uq,sc3eval}.

\paragraph{Benchmarking embodied world models.}
A parallel line of work scores the predictions of world models themselves~\cite{robotrustbench}, including their scene, motion, and semantic quality~\cite{ewmbench}, whether they follow off-distribution or counterfactual actions~\cite{worldsimprobe,worldsync}, and their optimism under failure-inducing actions~\cite{mirabench}, with predictions compared against paired real executions~\cite{worldoracle}.
While these benchmarks score what the model renders, we score what it concludes about a policy, including closed-loop rollouts that have no ground-truth video.

\section{World Models as Policy Evaluators}
\label{sec:method}
To study world models as policy evaluators, we need an evaluator whose design choices can be controlled and a protocol that audits its verdicts.
We first formulate the problem (\cref{sec:formulation}), and then present the two in \cref{sec:instrument,sec:protocol}.

\begin{figure*}[t]
  \centering
  \includegraphics[width=0.95\textwidth]{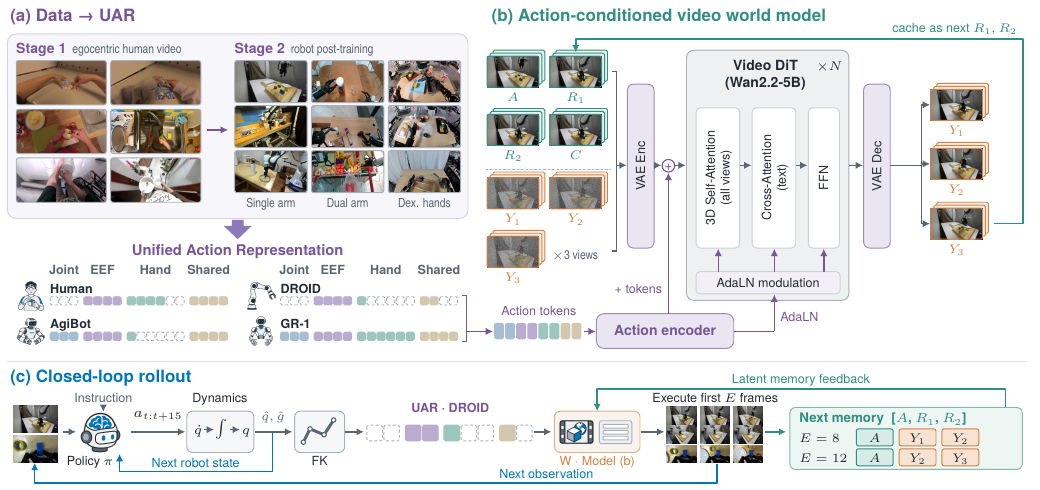}
  \caption{\textbf{The world model under study.}
  (a)~Pretraining on egocentric human video (Stage~1) and post-training on one robot (Stage~2). Human and robot motion share the slots of a unified action representation (UAR); dashed squares are unobserved slots (value and mask zero).
  (b)~For each view, the clean latents of the anchor $A$, the last executed window $R_1,R_2$, and the current frame $C$ condition the generation of the next 12 frames $Y_{1:3}$.
  (c)~In closed loop, the dynamics model $D$ maps the policy's commands to robot states, and after $E{=}8$ executed steps their latents become the next memory; open-loop replay substitutes measured states for $D$.
  Frames are real DROID recordings.}
  \label{fig:method}
\end{figure*}

\subsection{Problem formulation}
\label{sec:formulation}
\paragraph{Action-conditioned world model.}
A policy $\pi$ maps the current observation $o_t$ (external and wrist images), the proprioceptive state $s_t$, and a language instruction $\ell$ to a chunk of actions $a_{t:t+H}$.
An action-conditioned world model then predicts the next chunk of observations given the history and the actions to be executed.
We factor it into a dynamics model $D$ that maps the commanded actions to robot states and a video model $W$ that renders these states,
\begin{equation}
  \begin{aligned}
  \hat{s}_{t+1:t+H} &= D\big(\hat{s}_t, a_{t:t+H}\big),\\
  \hat{o}_{t+1:t+H} &\sim W\big(\cdot \mid \hat{o}_{\le t}, \hat{s}_{t:t+H};\, \xi\big),
  \end{aligned}
  \label{eq:wm}
\end{equation}
where $\xi$ is the sampling noise of the generator.
The predicted states also supply the policy's proprioception, and conditioning $W$ on states rather than commands gives open-loop replay and closed-loop evaluation the same interface.

\paragraph{The world model as an evaluator.}
A real trial starts from an initial condition $x_0=(o_0,s_0,\ell)$, runs $\pi$ on the robot, and ends with a binary success $y\in\{0,1\}$.
Over a set $\mathcal{X}$ of initial conditions, the real success rate is $R(\pi)=\frac{1}{|\mathcal{X}|}\sum_{x_0\in\mathcal{X}} y(\pi,x_0)$.
Similarly, a world-model evaluator starts from the same $x_0$ and generates an imagined rollout.
A judge $J$ then maps the rollout to a success probability $\hat{q}$ and a verdict $\hat{y}=\mathbf{1}[\hat{q}\ge 0.5]$, which yields the estimate $\hat{R}(\pi)=\frac{1}{|\mathcal{X}|}\sum_{x_0}\hat{y}(\pi,x_0)$.
We call an evaluator reliable if its verdicts agree with the real outcomes ($\hat{y}=y$), and not merely if $\hat{R}$ ranks policies like $R$.
In \emph{open-loop replay}, $W$ is conditioned on the robot states $s^{\text{real}}_{1:T}$ measured in a real trial, whose video and outcome are known. This setting therefore calibrates the instrument, but it cannot evaluate a new policy.
In \emph{closed-loop evaluation}, in contrast, the policy acts on what $W$ generates, as in practice. In this case, no ground-truth video exists, and errors of the world model are entangled with failures of the policy.

\subsection{Designing the world-model evaluator}
\label{sec:instrument}
Beyond being a video generator, a policy evaluator must (i) render the hand--object interactions that decide success although robot data are limited, (ii) accept the data of real evaluation platforms, which lack camera calibration, and (iii) stay stable over the many rounds of a closed-loop rollout.
Our design addresses each of them in turn and follows the recipe of recent ACWMs~\cite{dreamdojo}, in which a pretrained video generator is first adapted to actions on egocentric human video and then post-trained on the target robot (\cref{fig:method}a).

\paragraph{Human-video pretraining with a unified action representation.}
Egocentric human video shows hands manipulating objects at a scale that robot data do not reach.
To make use of it, we write human and robot motion into the same per-frame vector of a unified action representation (UAR). Its slots cover the arms, end-effector poses, grippers, fingertips, and camera ego-motion, each with a binary mask that distinguishes an unobserved quantity from zero motion (supplementary material). As a result, one action encoder carries over from human video to the robot unchanged.

\paragraph{Base-frame state conditioning without camera extrinsics.}
Conditions that project the end effector or render the robot into the image need camera calibration (\cref{tab:acwm}). However, DROID and RoboArena provide no usable camera extrinsics.
We therefore express robot end-effector poses and gripper openings in the robot base frame with the camera slots masked, while egocentric wrist poses are expressed in the camera frame of the first frame of the clip.
For the backbone, we fine-tune all transformer blocks of Wan2.2-TI2V-5B~\cite{wan}, inject the UAR into every latent frame, and generate the two external views and the wrist view jointly.

\paragraph{Video memory with latent reuse.}
Since a 30\,s closed-loop rollout takes many autoregressive rounds, the model needs context beyond the current frame, and its errors must not compound (\cref{fig:method}b).
Specifically, for each view the model receives the latent sequence $[A, R_1, R_2, C \,|\, Y_1, Y_2, Y_3]$, which consists of an anchor $A$ that preserves the initial appearance of the scene, the last two latents $R_1,R_2$ of the previously executed window, and the current frame $C$. Only the three future latents (12 frames) are generated.
During a rollout, $R_1,R_2$ are reused from the generated latents without re-encoding, which avoids color drift. In addition, the history latents are lightly noised during post-training, in the spirit of diffusion forcing~\cite{diffusionforcing}, to limit compounding errors.

\paragraph{Controlled variants and other embodiments.}
The controlled variants stop post-training early, skip human-video pretraining, or mix real policy rollouts into post-training, since DROID demonstrations rarely show how a policy fails (\cref{sec:exp_setup}).
Moreover, since it needs no camera extrinsics, the design also carries over to GR-1 and AgiBot, with open-loop fidelity close to DreamDojo~\cite{dreamdojo} on GR-1 and higher on AgiBot (supplementary material).

\subsection{Evaluation protocol}
\label{sec:protocol}
\label{sec:pipeline}

\begin{figure*}[t]
  \centering
  \includegraphics[width=0.95\textwidth]{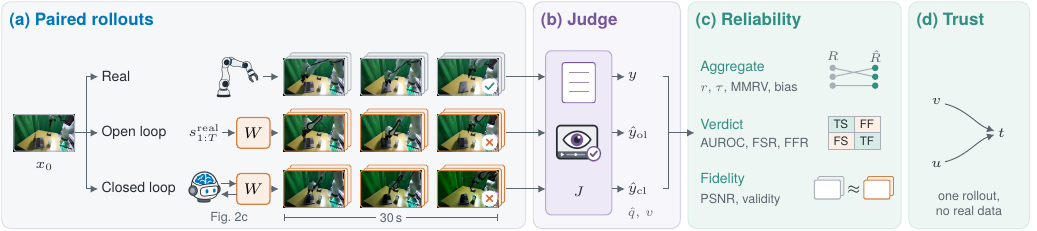}
  \caption{\textbf{The \bench{} evaluation protocol.}
  (a)~Every imagined rollout (orange) starts from the initial condition $x_0$ of a real trial (gray). Open-loop replay renders the states $s^{\mathrm{real}}_{1:T}$ measured in that trial, and in closed loop the policy acts on generated observations for 30\,s (\cref{fig:method}c).
  (b)~One judge $J$ with a written criterion per task scores real and imagined rollouts, returning the verdict, the success probability $\hat{q}$, and the validity $v$.
  (c)~Verdicts are compared with real outcomes over task--policy cells and trial by trial, next to the fidelity of the video (\cref{sec:metrics}).
  (d)~Validity and judge uncertainty $u$ of a single rollout are tested as trust scores $t$ (\cref{sec:trust}).
  Frames: a real success at closing a laptop that Ego-100k renders in both settings with the laptop still open, so both verdicts are false failures. TS/TF/FS/FF: true/false successes/failures.}
  \label{fig:protocol}
\end{figure*}

\paragraph{Open-loop replay and closing the loop.}
In open-loop replay, we substitute the measured states $s^{\text{real}}_{1:T}$ for the output of $D$ over the full real trial. Note that these states are privileged, since they already reflect the contacts of the real execution, \eg a gripper that closes fully on nothing.
In closed loop, however, policies output joint-velocity commands. We therefore use the action adapter released with Ctrl-World~\cite{ctrlworld} as a dynamics model $D$, which predicts joint positions while the gripper opening follows the policy's command, to map each command chunk to states, and forward kinematics then gives the base-frame end-effector pose for the UAR slots (\cref{fig:method}c).
At each step, $a_{t:t+H}\sim\pi(\hat{o}_t,\hat{s}_t,\ell)$, $W$ renders the next chunk with \cref{eq:wm}, and, as on the real robot, the first $E{=}8$ commands are executed before the policy is queried again.
For a fair comparison, Ctrl-World is evaluated with the same $D$, so that the two differ only in the world model.
A closed-loop rollout runs for a fixed horizon, and its ground truth is whether the paired real trial succeeded within it.
However, because policy and world are stochastic, even a perfect world model would not reproduce every verdict. We therefore take the agreement between repeated real trials as the ceiling.

\paragraph{Reliability metrics.}
\label{sec:metrics}
The judge scores the three views of each finished rollout, with the same metrics in both settings (\cref{fig:protocol}c).
At the \emph{aggregate} level, we follow~\cite{ctrlworld} and report the Pearson correlation $r$, Kendall's $\tau$, and the mean maximum rank violation (MMRV)~\cite{simpler} between $R$ and $\hat{R}$ over task--policy cells. Since these are blind to a constant offset, we add the mean absolute error and the signed bias.
At the \emph{verdict} level, we report the AUROC of $\hat{q}$, the agreement of $\hat{y}$ with $y$, and its two error rates. The false-success rate (FSR) is the share of real failures that are judged successes and measures optimism, whereas the false-failure rate (FFR) is the share of real successes that are judged failures and measures pessimism (definitions in the supplementary material).

\paragraph{Video quality.}
\emph{Paired} metrics compare an open-loop replay with the real video of the same motion, namely PSNR, SSIM, LPIPS, and a paired variant of the foreground displacement error (FDCE)~\cite{cdlam}.
\emph{Reference-free} ratings, in contrast, apply to both settings.
Among them, \emph{Perspectivity} rates 3D consistency on the rubric of WorldArena~\cite{worldarena}, and \emph{validity} rates on a 1--5 scale whether the rollout is clear enough for its outcome to be determined.
We regard a rollout with validity at most 2 as \emph{invalid} but keep it in every agreement metric, since dropping it would flatter the evaluator.

\paragraph{Rollout-level trust.}
\label{sec:trust}
Finally, we test whether signals of a single imagined rollout can identify unreliable verdicts without real-world data (\cref{fig:protocol}d). These are an artifact score derived from validity, the judge's confidence $c=|2\hat{q}-1|$ (uncertainty $u=1-c$), and their logistic combination, fitted with whole tasks held out.
We then keep the most trusted fraction of rollouts and compare the resulting agreement with that of random retention.

\section{Experiments}
\label{sec:experiments}

We ask whether aggregate agreement implies reliable verdicts (\cref{sec:exp_verdict}), what makes a reliable evaluator (\cref{sec:exp_factors}), and whether it knows which of its verdicts to trust (\cref{sec:exp_trust}).

\subsection{Experimental setup}
\label{sec:exp_setup}

\begin{table}[t]
  \centering
  \small
  \setlength{\tabcolsep}{3.5pt}
  \caption{World models. Our four share architecture, DROID split, and inference settings; each 20k-step model changes one choice.}
  \label{tab:models}
  \begin{tabular}{@{}llll@{}}
    \toprule
    Evaluator & Initialization & Post-training data & Steps \\
    \midrule
    Ego-100k & Egocentric & DROID & 100k \\
    Ego-20k & Egocentric & DROID & 20k \\
    \quad Wan-init & Wan2.2 & DROID & 20k \\
    \quad + real rollouts & Egocentric & DROID + rollouts & 20k \\
    Ctrl-World~\cite{ctrlworld} & \multicolumn{3}{l}{released DROID checkpoint} \\
    \bottomrule
  \end{tabular}
\end{table}

\begin{table*}[t]
  \centering
  \small
  \setlength{\tabcolsep}{6pt}
  \caption{Reliability of world-model evaluators against real outcomes on our robot (\cref{sec:metrics}). Aggregate metrics over the 21 task--policy cells; Agree., FSR, and FFR in \%, invalid rollouts included.
  \emph{Real video}: the same judge on the real videos. \emph{Real repeat}: agreement between repeated real trials (closed-loop ceiling). Bold: best world model per setting.}
  \label{tab:main}
  \begin{tabular}{@{}ll ccccc cccc@{}}
    \toprule
    & & \multicolumn{5}{c}{Aggregate (task--policy cells)} & \multicolumn{4}{c}{Verdict} \\
    \cmidrule(lr){3-7}\cmidrule(l){8-11}
    Setting & Evaluator & $r$$\uparrow$ & $\tau$$\uparrow$ & MMRV$\downarrow$ & MAE$\downarrow$ & Bias$\to$0 & AUROC$\uparrow$ & Agree.$\uparrow$ & FSR$\downarrow$ & FFR$\downarrow$ \\
    \midrule
    \multirow{6}{*}{Open loop}
      & \textit{Real video} & 0.99 & 0.97 & 0.01 & 0.02 & $+$0.00 & 1.00 & 97.1 & 5.0 & 1.8 \\
      & Ctrl-World~\cite{ctrlworld} & 0.67 & 0.50 & 0.34 & \textbf{0.34} & \textbf{$-$0.33} & \textbf{0.75} & \textbf{60.9} & 8.5 & \textbf{54.7} \\
      & Ego-100k & \textbf{0.69} & \textbf{0.61} & \textbf{0.29} & 0.43 & $-$0.43 & \textbf{0.75} & 53.9 & 5.0 & 66.9 \\
      & Ego-20k & 0.24 & 0.13 & 0.58 & 0.48 & $-$0.47 & 0.65 & 47.7 & 7.8 & 74.8 \\
      & \quad Wan-init & 0.15 & 0.03 & 0.67 & 0.59 & $-$0.59 & 0.57 & 39.4 & \textbf{2.1} & 90.3 \\
      & \quad + real rollouts & 0.36 & 0.30 & 0.57 & 0.50 & $-$0.50 & 0.67 & 48.2 & 3.5 & 76.3 \\
    \midrule
    \multirow{6}{*}{Closed loop}
      & Ctrl-World~\cite{ctrlworld} & 0.40 & 0.32 & 0.51 & \textbf{0.36} & \textbf{$-$0.32} & 0.60 & 49.6 & 22.7 & \textbf{69.6} \\
      & Ego-100k & \textbf{0.51} & \textbf{0.44} & \textbf{0.39} & 0.38 & $-$0.36 & \textbf{0.66} & \textbf{52.3} & 14.5 & 70.9 \\
      & Ego-20k & 0.49 & 0.35 & 0.51 & 0.41 & $-$0.41 & \textbf{0.66} & 51.3 & 9.3 & 76.1 \\
      & \quad Wan-init & 0.29 & 0.16 & 0.65 & 0.47 & $-$0.46 & 0.63 & 47.5 & \textbf{8.1} & 83.4 \\
      & \quad + real rollouts & 0.37 & 0.28 & 0.56 & 0.45 & $-$0.45 & 0.60 & 47.5 & 9.9 & 82.2 \\
      & \textit{Real repeat} & -- & -- & -- & -- & -- & -- & 71.4 & -- & -- \\
    \bottomrule
  \end{tabular}
\end{table*}

\begin{table}[t]
  \centering
  \small
  \setlength{\tabcolsep}{5pt}
  \caption{Open-loop verdicts on RoboArena (119 episodes, 107 real failures and 12 real successes; too few successes for aggregate metrics). In \%, except AUROC. Bold: best world model.}
  \label{tab:roboarena}
  \begin{tabular}{@{}l cccc@{}}
    \toprule
    Evaluator & AUROC$\uparrow$ & Agree.$\uparrow$ & FSR$\downarrow$ & FFR$\downarrow$ \\
    \midrule
    \textit{Real video} & 0.92 & 95.8 & 2.8 & 16.7 \\
    Ctrl-World~\cite{ctrlworld} & 0.81 & 91.6 & 2.8 & 58.3 \\
    Ego-100k & 0.83 & 93.3 & 3.7 & \textbf{33.3} \\
    Ego-20k & 0.75 & 90.8 & 1.9 & 75.0 \\
    \quad Wan-init & 0.78 & 91.6 & \textbf{0.9} & 75.0 \\
    \quad + real rollouts & \textbf{0.88} & \textbf{94.1} & \textbf{0.9} & 50.0 \\
    \bottomrule
  \end{tabular}
\end{table}

\paragraph{Real-robot benchmark.}
We reproduce the DROID setup~\cite{droid}, a Franka Research~3 arm with two external cameras and a wrist camera, and run the released DROID checkpoints of $\pi_0$~\cite{pi0}, $\pi_0$-FAST~\cite{fast}, and $\pi_{0.5}$~\cite{pi05} on seven tasks that cover rigid, articulated, and deformable objects.
Each policy runs 20 trials per task, 16 from free arrangements and 4 repeated from one fixed arrangement, which give the real-world ceiling.
The operator labels success on site with a written criterion per task, reviewed against the videos.
This yields 419 real trials, 66\% of which succeed (statistics per task and policy in the supplementary material).

\paragraph{RoboArena.}
To test for optimism on natural policy failures from other sites and further policies, we replay 119 real episodes of six policies from the RoboArena release~\cite{roboarena}.
On this set, we report verdict-level metrics only (selection in the supplementary material).

\paragraph{World models.}
\emph{Ego-100k} (\cref{sec:instrument}) is pretrained on 2.23M egocentric clips from Ego4D~\cite{ego4d}, EPIC-KITCHENS~\cite{epickitchens}, EgoDex~\cite{egodex}, EgoScale~\cite{egoscale}, and others, and post-trained on DROID for 100k steps.
Three 20k-step models isolate one choice each (\cref{tab:models}): \emph{Ego-20k} stops the same run at 20k, \emph{Wan-init} skips egocentric pretraining, and \emph{+ real rollouts} draws a quarter of each batch in its last 5k steps from RoboArena rollouts of other DROID sites, with all evaluation sessions held out.
As an external reference, \emph{Ctrl-World}~\cite{ctrlworld} uses its released checkpoint and native sampler.
Each model is trained once (details in the supplementary material).

\paragraph{Rollouts.}
Each world model generates one rollout per trial and setting. A closed-loop rollout lasts 450 frames (30\,s at the model's nominal 15\,Hz), which gives the policy about 20\% more commands than the real robot executes and thus can only make success easier (supplementary material).

\paragraph{Judge.}
All videos, both real and generated, are scored by GPT-6.1-sol, blind to the source of the video, the policy, and the real label.
For each task, the judge receives a criterion card with the operator's definition of success and the near misses that do not count, refined on real videos only.
On the real videos, it agrees with the human labels on 97.1\% of our trials and 95.8\% of the RoboArena episodes (\cref{tab:main,tab:roboarena}, \emph{Real video}).
In a blind human check of 128 generated rollouts, annotators further confirm 81\% of the false failures, so the disagreement reported below comes mainly from the world models (supplementary material).
The fidelity ratings use the same model in separate queries.

\begin{table*}[t]
  \centering
  \small
  \setlength{\tabcolsep}{4pt}
  \caption{Fidelity of the generated videos (\cref{sec:metrics}).
  Paired metrics compare each open-loop replay with the real video of the same motion (FDCE in px, averaged over rollouts whose three views all yield a valid track; 75--84 of 119 on RoboArena).
  $\Delta$Persp.\ and $\Delta$Valid.\ are the Perspectivity (0--1) and validity (1--5) ratings minus those of the paired real video.
  Closed loop has no paired video, so absolute ratings are given (\textit{Real video}: real videos of the same initial conditions).
  Inv.: share of rollouts with validity $\le 2$, in \%.
  Bold: best per setting.}
  \label{tab:fidelity}
  \resizebox{\textwidth}{!}{%
  \begin{tabular}{@{}l cccc ccc @{\hspace{12pt}} cccc ccc @{\hspace{12pt}} ccc@{}}
    \toprule
    & \multicolumn{7}{c}{Open loop, our robot} & \multicolumn{7}{c}{Open loop, RoboArena} & \multicolumn{3}{c}{Closed loop, our robot} \\
    \cmidrule(lr){2-8}\cmidrule(lr){9-15}\cmidrule(l){16-18}
    Evaluator & PSNR$\uparrow$ & SSIM$\uparrow$ & LPIPS$\downarrow$ & FDCE$\downarrow$ & $\Delta$Persp.$\to$0 & $\Delta$Valid.$\to$0 & Inv.$\downarrow$ & PSNR$\uparrow$ & SSIM$\uparrow$ & LPIPS$\downarrow$ & FDCE$\downarrow$ & $\Delta$Persp.$\to$0 & $\Delta$Valid.$\to$0 & Inv.$\downarrow$ & Persp.$\uparrow$ & Valid.$\uparrow$ & Inv.$\downarrow$ \\
    \midrule
    \textit{Real video} & -- & -- & -- & -- & 0 & 0 & 0.0 & -- & -- & -- & -- & 0 & 0 & 1.7 & 0.938 & 4.95 & 0.0 \\
    Ctrl-World~\cite{ctrlworld} & \textbf{19.32} & \textbf{0.764} & \textbf{0.192} & \textbf{4.57} & $-$0.134 & $-$1.69 & 21.7 & 22.56 & 0.771 & 0.157 & 4.06 & $-$0.103 & $-$0.81 & 13.4 & 0.782 & 2.90 & 38.9 \\
    Ego-100k & 18.50 & 0.734 & 0.198 & 4.78 & \textbf{$-$0.068} & \textbf{$-$1.10} & \textbf{6.2} & 22.46 & 0.774 & 0.139 & 4.68 & \textbf{$-$0.023} & \textbf{$-$0.45} & 7.6 & \textbf{0.806} & \textbf{3.53} & \textbf{14.3} \\
    Ego-20k & 17.61 & 0.729 & 0.230 & 7.81 & $-$0.092 & $-$1.47 & 16.9 & 21.89 & 0.770 & 0.152 & 5.52 & $-$0.034 & $-$0.51 & \textbf{2.5} & 0.789 & 2.95 & 35.3 \\
    \quad Wan-init & 16.78 & 0.713 & 0.258 & 9.26 & $-$0.071 & $-$1.33 & 15.5 & 20.93 & 0.753 & 0.172 & 6.25 & $-$0.025 & $-$0.58 & 5.9 & 0.785 & 2.88 & 37.2 \\
    \quad + real rollouts & 17.93 & 0.737 & 0.218 & 6.51 & $-$0.111 & $-$1.48 & 17.2 & \textbf{22.58} & \textbf{0.785} & \textbf{0.135} & \textbf{4.00} & $-$0.029 & $-$0.54 & 5.0 & 0.774 & 2.90 & 34.8 \\
    \bottomrule
  \end{tabular}}
\end{table*}

\subsection{Aggregate agreement versus individual verdicts}
\label{sec:exp_verdict}

\paragraph{Correlation is not agreement.}
At the level of policies, Ego-100k looks like a good evaluator, as it ranks $\pi_0$, $\pi_0$-FAST, and $\pi_{0.5}$ in the real order ($\tau=1$), and so do Ctrl-World, Ego-20k, and Wan-init.
However, 46\% of its verdicts are wrong, and its success rates are 43 points too low.
In fact, the ranking already degrades over task--policy cells ($\tau=0.61$, compared with 0.97 for the judge on real video), and no world model agrees with more than 61\% of the individual outcomes, even though the measured motion is given (\cref{tab:main}, \cref{fig:teaser}b). Therefore, a correct policy ranking says little about trust on a task, let alone on a trial.

\paragraph{World models are pessimistic.}
We further observe that the errors are one-sided.
The world models accept real failures about as rarely as the judge does on real video, but they reject more than half of the real successes (FFR 55--90\%, compared with 1.8\% on real video). In other words, they fail to render successes that the robot achieved (\cref{fig:teaser}a) and thus predict success rates of only 7--33\%, whereas the robot succeeds in 66\% of trials.
Notably, these errors are rarely degraded videos, as at most 21\% of the false failures fall on invalid rollouts. Instead, the typical one is a clean, plausible video in which the success simply does not happen (examples in the supplementary material).
RoboArena shows the same direction (\cref{tab:roboarena}). There, the world models accept almost no real failure but miss a third to three quarters of the real successes, and their high agreement merely reflects that failures dominate the set.

\paragraph{Why pessimism, not optimism.}
Prior work reports that world models are optimistic in open-loop replay~\cite{dreamdojo,mirabench,dreamtrue}.
We believe that two differences can explain the opposite finding.
The first is which actions are replayed.
Optimism is typically measured under failure-inducing actions~\cite{mirabench}, where a model trained mostly on successful demonstrations may complete the task regardless.
In contrast, we replay natural trials of real policies, two thirds of which succeed, and each of them hinges on a brief contact that changes the state of an object, \eg a lid closes or a block lands in a plate.
In such cases, the world models reproduce the arm motion but often leave the object unchanged or corrupted (\cref{fig:teaser}a, \cref{fig:protocol,fig:contact}). This suggests that rendering contact-induced changes of object state, rather than image quality, is what limits these evaluators.
The second difference is the judge. A judge not calibrated on real video can accept near misses in real and generated videos alike, which masks false failures.
Our judge, in contrast, is calibrated on real video with explicit near misses, and its errors are reported alongside every evaluator.

\paragraph{Closed loop.}
When the policy acts on generated frames, all five world models agree with the robot on only about half of the trials (47.5--52.3\%), which is well below the 71.4\% between repeated real trials, and the errors remain pessimistic (\cref{tab:main}).
Meanwhile, the differences between models largely vanish and the order changes, as Ctrl-World now accepts the most real failures, whereas Ego-100k has the highest agreement and ranks cells best.
Unlike in open loop, errors here compound into degraded videos. More than a third of the rollouts are invalid for every model except Ego-100k (14\%, \cref{sec:exp_factors}), and about half of the false failures of these models fall on invalid rollouts, in addition to the clean false failures seen in open loop.

\subsection{What makes a reliable evaluator}
\label{sec:exp_factors}

\begin{table}[t]
  \centering
  \small
  \setlength{\tabcolsep}{2.6pt}
  \caption{Effect of single training choices: paired differences over the 419 trials (variant minus reference) with bootstrap intervals in brackets; Agree.\ and FFR in points. Bold: interval excludes zero.}
  \label{tab:factors}
  \resizebox{\linewidth}{!}{%
  \begin{tabular}{@{}l ccc c@{}}
    \toprule
    Comparison & $\Delta$Agree. & $\Delta$FFR & $\Delta$AUROC & $\Delta$PSNR \\
    \midrule
    \multicolumn{5}{@{}l}{\textit{Open loop}} \\
    Ego-20k vs.\ Wan-init & \textbf{$+$8.4} {\scriptsize$[4.8, 11.9]$} & \textbf{$-$15.5} {\scriptsize$[-20.4, -11.2]$} & \textbf{$+$0.08} {\scriptsize$[0.03, 0.14]$} & $+$0.83 \\
    Ego-100k vs.\ Ego-20k     & \textbf{$+$6.2} {\scriptsize$[1.9, 10.5]$} & \textbf{$-$7.9} {\scriptsize$[-13.9, -1.8]$} & \textbf{$+$0.10} {\scriptsize$[0.05, 0.14]$} & $+$0.90 \\
    + real rollouts vs.\ Ego-20k & $+$0.5 {\scriptsize$[-3.1, 4.3]$} & $+$1.4 {\scriptsize$[-3.7, 6.5]$} & $+$0.02 {\scriptsize$[-0.02, 0.07]$} & $+$0.33 \\
    Ego-100k vs.\ Ctrl-World   & \textbf{$-$6.9} {\scriptsize$[-11.9, -1.7]$} & \textbf{$+$12.2} {\scriptsize$[5.1, 19.5]$} & 0.00 {\scriptsize$[-0.06, 0.05]$} & $-$0.82 \\
    \midrule
    \multicolumn{5}{@{}l}{\textit{Closed loop}} \\
    Ego-20k vs.\ Wan-init & $+$3.8 {\scriptsize$[-0.5, 8.1]$} & \textbf{$-$7.3} {\scriptsize$[-13.7, -1.2]$} & $+$0.03 {\scriptsize$[-0.02, 0.09]$} & -- \\
    Ego-100k vs.\ Ego-20k     & $+$1.0 {\scriptsize$[-3.3, 5.3]$} & $-$5.3 {\scriptsize$[-11.7, 1.2]$} & 0.00 {\scriptsize$[-0.06, 0.05]$} & -- \\
    + real rollouts vs.\ Ego-20k & \textbf{$-$3.8} {\scriptsize$[-7.6, -0.2]$} & \textbf{$+$6.1} {\scriptsize$[0.9, 11.6]$} & \textbf{$-$0.07} {\scriptsize$[-0.12, -0.01]$} & -- \\
    Ego-100k vs.\ Ctrl-World   & $+$2.6 {\scriptsize$[-2.4, 8.1]$} & $+$1.2 {\scriptsize$[-6.3, 8.1]$} & \textbf{$+$0.06} {\scriptsize$[0.01, 0.12]$} & -- \\
    \bottomrule
  \end{tabular}}
\end{table}

\begin{figure}[t]
  \centering
  \includegraphics[width=0.9\linewidth]{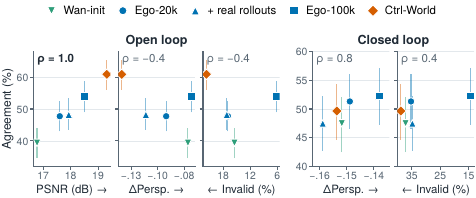}
  \caption{Agreement against video fidelity for the five world models in open loop (left three panels) and closed loop (right two, reference-free only). Bars: bootstrap intervals. $\rho$: Spearman correlation (positive: better fidelity, higher agreement).}
  \label{fig:factors}
\end{figure}

\begin{figure*}[t]
  \centering
  \includegraphics[width=0.92\textwidth]{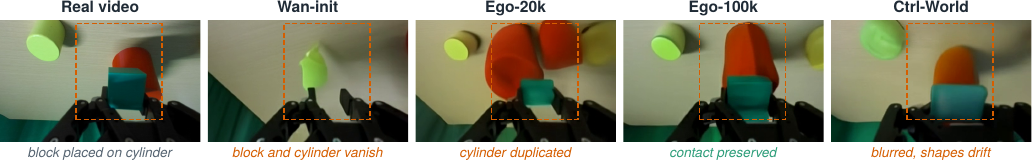}
  \caption{Contact on one trial of our robot (\emph{stack the green block on the red cylinder}): wrist view at the same frame of the real video and of each open-loop replay. Dashed box: contact region. A single example; image detail alone does not decide the verdict.}
  \label{fig:contact}
\end{figure*}

\paragraph{Egocentric pretraining.}
With identical 20k-step post-training, egocentric pretraining raises open-loop agreement by 8.4 points over Wan-init, and it does so by removing false failures (\cref{tab:factors}), \eg by keeping objects in the scene at contact, whose shape longer post-training then sharpens (\cref{fig:contact}). In closed loop, false failures also fall, although the gain in agreement is not significant.
Interestingly, when only 10\% of DROID is used, the PSNR lead of the egocentric initialization shrinks during post-training while its lead in agreement grows (supplementary material). This indicates that the contribution of human video is not captured by pixel fidelity alone.

\begin{figure*}[t]
  \centering
  \includegraphics[width=0.86\textwidth]{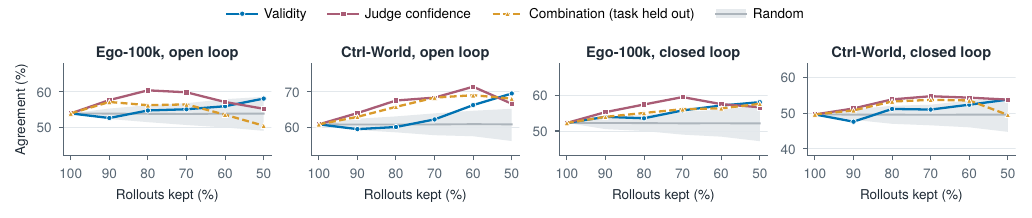}
  \caption{Selective evaluation on our robot (419 trials): agreement as the least-trusted rollouts are removed, ranked by validity, judge confidence, or their task-held-out combination. Gray: random retention; a useful signal rises above it.}
  \label{fig:trust}
\end{figure*}

\paragraph{Longer post-training.}
Continuing post-training from 20k to 100k steps raises open-loop agreement by a further 6.2 points and restores the ranking of cells ($\tau$ from 0.13 to 0.61), and the gain carries over to RoboArena.
In closed loop, its main effect is stability, as the invalid rate falls from 35\% to 14\% while agreement barely changes.
Even so, Ego-100k agrees less often than Ctrl-World in open loop at equal AUROC. The gap thus lies in the operating point, as Ctrl-World is less pessimistic.

\paragraph{Real policy rollouts.}
Mixing in real policy rollouts makes the evaluator more accurate in the setting these rollouts come from. On RoboArena, whose sites supply the added rollouts (with all evaluation sessions held out), this variant reaches the highest AUROC, agreement, and paired fidelity of all world models and recovers a third of the successes that Ego-20k misses (\cref{tab:roboarena,tab:fidelity}).
On our robot, whose site is not among those of the added rollouts, open-loop agreement stays at the level of Ego-20k ($+0.5$ points) and closed-loop agreement is 3.8 points lower (\cref{tab:factors}). This suggests that rollouts are best collected in the setting in which the evaluator will be used.

\paragraph{Does video fidelity predict reliability?}
Across models, paired fidelity does. In open loop, PSNR, LPIPS, and FDCE order the five models exactly as agreement does (Spearman $\rho=1$, \cref{tab:fidelity,fig:factors}), whereas reference-free ratings do not.
In closed loop, where a new policy is evaluated, only reference-free ratings exist. They follow agreement only roughly, and with five models this is merely suggestive.
Within a model, however, fidelity is a weak guide to individual verdicts (AUROC of about 0.65 on real successes).

\subsection{Knowing when to trust the evaluator}
\label{sec:exp_trust}

An error that comes with a degraded video or a hesitant judge leaves a trace. In contrast, a clean video without the success leaves none, and the judge rejects it confidently (\cref{fig:trust}).
Since Ctrl-World's errors are more often of the first kind and Ego-100k's of the second (21.7\% vs.\ 6.2\% invalid open-loop rollouts), the same signals help one but mislead the other. A signal validated on one world model thus cannot simply be reused for another.

\paragraph{Open loop.}
For example, keeping the 50\% most valid rollouts raises the agreement of Ctrl-World from 60.9\% to 69.5\%, but that of Ego-100k only from 53.9\% to 58.1\%.
Moreover, the judge's confidence is misleading on real successes (AUROC 0.37 pooled, below chance), because it is most sure of the clean false failures.
As a result, for Ego-100k, keeping the 70\% most confident verdicts raises agreement to 59.9\% only by discarding real successes (65\% retained, compared with 79\% of the failures), whereas for Ctrl-World it reaches 68.4\% and retains both alike.
Finally, the combination of the two signals transfers to held-out tasks for Ctrl-World (AUROC 0.62), but not for Ego-100k (0.48).

\paragraph{Closed loop.}
With degraded videos behind about half of the false failures, validity becomes more useful. Specifically, keeping the 70\% most valid rollouts raises agreement from 52.3\% to 55.8\% for Ego-100k and from 51.3\% to 56.1\% for Ego-20k.
The judge's confidence, however, remains misleading on real successes (AUROC 0.44).

\section{Conclusion}
\label{sec:conclusion}
With \bench{}, we measured world models against paired real trials with one judge and one set of metrics.
We found that their dominant error is pessimism, \ie clean videos in which a real success never happens, and that neither policy rankings nor single-rollout trust signals reveal it.
We therefore recommend reporting verdict-level agreement, its direction, and the judge's errors on real video alongside aggregate correlation, and validating trust signals per world model.
In practice, an evaluator can first be audited by open-loop replay of real trials from the target setup, before its closed-loop verdicts on a new policy are used.
Although egocentric pretraining and longer post-training reduce false failures, even our most stable evaluator agrees with the robot on only about half of the closed-loop trials, versus 71\% between repeated real trials. The missing successes point to contact-induced changes of object state as the next target.

\iftoggle{cvprfinal}{}{\clearpage}
\section*{LLM Usage Statement}
\label{sec:llm_usage}

GPT-6.1-Sol (OpenAI) serves as the success and fidelity judge in our evaluation protocol (\cref{sec:exp_setup}).
Codex (OpenAI) and Claude (Anthropic) assisted with language editing of all sections and with code writing and debugging; no AI tools generated images.
All AI-assisted content was reviewed by the authors, who take full responsibility for this manuscript.

\iftoggle{cvprfinal}{%
\section*{Code and Data Availability}
The inference and evaluation code is available at \url{https://github.com/robbyant-research/TwinTrial}, the model weights at \url{https://huggingface.co/Robbyant-Research/TwinTrial-WM}, and the 419 real trials, together with the per-case verdicts behind our tables, at \url{https://huggingface.co/datasets/Robbyant-Research/TwinTrial-Franka419}.\par
\section*{Acknowledgments}
This work was supported by Ant Group Research Intern Program.\par
}{}
{
    \small
    \bibliographystyle{ieeenat_fullname}
    \bibliography{main}
}

\def\InlineSupplement{}
\appendix
\renewcommand{\thesection}{S\arabic{section}}
\renewcommand{\thetable}{S\arabic{table}}
\renewcommand{\thefigure}{S\arabic{figure}}
\renewcommand{\theequation}{S\arabic{equation}}
\renewcommand{\thelstlisting}{S\arabic{lstlisting}}
\crefname{lstlisting}{Listing}{Listings}
\Crefname{lstlisting}{Listing}{Listings}
\setcounter{table}{0}
\setcounter{figure}{0}
\setcounter{equation}{0}
\clearpage
\ifdefined\InlineSupplement\else\setcounter{page}{1}\fi
\maketitlesupplementary

This supplement follows the order of the main paper. Section, table, figure, and equation numbers prefixed with S refer to this document; all others refer to the main paper.
\cref{sec:supp_metrics} defines the metrics, \cref{sec:supp_arch,sec:supp_train} give the world model and its training and inference, and \cref{sec:supp_tasks} describes the real-robot benchmark and the RoboArena set.
\cref{sec:supp_judge,sec:supp_judge_gen} describe the judge and its human check on generated video.
\cref{sec:supp_stats,sec:supp_falsefail,sec:supp_trust} add statistics, intervals, examples, and the full trust results behind \cref{sec:experiments}, and \cref{sec:supp_fewdata,sec:supp_noise,sec:supp_xemb} report post-training with less robot data, the context-noise ablation, and other embodiments.
\cref{sec:supp_prompts} gives the judge prompts verbatim.
\ifdefined\InlineSupplement\else
The accompanying video archive (open \texttt{index.html}) shows real and generated videos side by side: the false failures of \cref{fig:falsefail} and the trials of \cref{fig:contact,fig:protocol}, closed-loop rollouts, RoboArena episodes, and other embodiments, together with episodes drawn at random within each category.
\fi

\section{Quality and reliability metrics}
\label{sec:supp_metrics}
\paragraph{Aggregate statistics.}
Given a set of policies or task--policy cells $\Pi$, the mean maximum rank violation~\cite{simpler} is
\begin{equation}
  \begin{aligned}
    \text{MMRV}&=\frac{1}{|\Pi|}\sum_{i}\max_{j}\,\text{RV}_{ij},\\
    \text{RV}_{ij}&=|R_i-R_j|\;\mathbf{1}\big[(\hat{R}_i<\hat{R}_j)\neq(R_i<R_j)\big],
  \end{aligned}
  \label{eq:mmrv}
\end{equation}
which weights each ranking error by the real performance gap it hides.
Calibration is $\text{MAE}=\frac{1}{|\Pi|}\sum_\pi|\hat{R}(\pi)-R(\pi)|$ and the signed bias is $b=\frac{1}{|\Pi|}\sum_\pi(\hat{R}(\pi)-R(\pi))$.
Tasks differ in difficulty, which alone inflates a correlation across cells, so we also report the correlation after subtracting each task's mean success rate on both sides, and Kendall's $\tau$ and MMRV computed within each task and averaged over tasks, as in SIMPLER~\cite{simpler}.
The same statistics apply to mean task progress; since real trials carry no human progress labels, the reference is the progress the same judge assigns to the real video, so progress agreement measures whether the world model reproduces what the judge sees in reality.

\paragraph{Verdict statistics.}
With the real outcome $y$ and the verdict $\hat{y}$ of a rollout, the agreement is $P(\hat{y}{=}y)$, the false-success rate is $\text{FSR}=P(\hat{y}{=}1\mid y{=}0)$, and the false-failure rate is $\text{FFR}=P(\hat{y}{=}0\mid y{=}1)$; the AUROC is that of the success probability $\hat{q}$ for $y$.
Agreement weights the two error rates by the share of real successes, so on a set dominated by failures it stays high even when most successes are missed.
For RoboArena we therefore also consider the balanced accuracy $1-(\text{FSR}+\text{FFR})/2$, which is 0.62--0.81 for the world models, compared with 0.90 for the judge on real video, while their agreement is 90.8--94.1\%.

\paragraph{Paired metrics.}
SSIM uses an $11{\times}11$ Gaussian window ($\sigma{=}1.5$).
The original FDCE compares the sets of foreground point displacements in a generated and a reference video with a symmetric Chamfer distance.
Because our generated and real videos start from the same frame, we instead track the same query points, seeded in the reference foreground, in both videos with the segmentation and tracking pipeline of~\cite{cdlam}, and compare corresponding displacements,
\begin{equation}
  \text{FDCE}=\frac{1}{|\mathcal{S}|}\sum_{s\in\mathcal{S}}\frac{1}{|\mathcal{P}_s|}\sum_{i\in\mathcal{P}_s}\big\|(\hat{q}^{\,s}_i-\hat{q}^{\,0}_i)-(q^{s}_i-q^{0}_i)\big\|_2,
  \label{eq:fdce}
\end{equation}
where $q^{s}_i$ and $\hat{q}^{\,s}_i$ are the positions of point $i$ at step $s$ in the real and generated video, and $\mathcal{P}_s$ contains the points visible in both.
Unlike the Chamfer form, the paired form also penalizes motion that has the right distribution of displacements but moves the wrong points.

\paragraph{Reference-free ratings.}
Both ratings are scored by the same vision-language model as the verdicts, in separate queries that never ask about success.
Perspectivity, which correlates with human ratings in WMBench~\cite{gigaworld}, shows each view as 16 uniformly spaced frames without the task instruction, so that the score cannot depend on whether the task appears accomplished; the 1--5 scores of the three views are averaged and divided by five.
Validity is rated after five artifact dimensions: clarity, integrity of the arm and gripper, object permanence, physical plausibility, and consistency across views; it sees the same tiled frames as the judge and receives the instruction only to locate the task-relevant objects.
Raw reference-free scores depend on the scene and the task as much as on the world model, and some reward inactivity, since a static video looks perfectly consistent; this is why open loop reports $\Delta=x_{\text{WM}}-x_{\text{real}}$ against the paired real video.
In closed loop the imagined trajectory may legitimately differ from the real one, so a paired $\Delta$ would mix fidelity with differences in outcome.
Fidelity is always computed on the full rollout.
WorldArena also scores instruction following, but in our setting this duplicates the success verdict.

\paragraph{Metric selection.}
We keep a metric only if it is a field standard or agrees with human ratings in WMBench~\cite{gigaworld} ($\rho\ge 0.7$), and if it does not reward degenerate baselines such as a static video or mismatched actions; since the WMBench correlations are computed across about a hundred world models, we treat them as a prior and re-test them on our data.

\paragraph{Predicting reliability from quality.}
WMBench relates metrics to human ratings across world models; with a handful of evaluators, a model-level correlation would carry little weight.
We test at the rollout level instead and report, for each quality metric, the AUROC with which it predicts whether the verdict of that rollout agrees with the real outcome.
Confidence intervals use 2{,}000 bootstrap resamples of initial conditions, and differences between world models are bootstrapped in pairs over the same conditions.

\section{Model architecture}
\label{sec:supp_arch}
\paragraph{Unified action representation.}
Each frame is described by a 256-dimensional vector: 128 values and, at the same offsets, 128 binary masks.
\Cref{tab:supp_uar} lists the slot groups.
An unobserved quantity has both value and mask set to zero.
On DROID, the right end-effector pose in the robot base frame, the right gripper, the time step, and the embodiment are observed.
The data-quality values are fixed to zero with their masks set to one for every robot sample, so they reveal neither the source nor the outcome of an episode, and all remaining slots, including the camera ego-motion, have zero values and masks.
The embodiment group holds four slots shared with the egocentric data and one slot, taken from the reserved range, that identifies the single-arm Franka robot.
Poses use the position and the first two columns of the rotation matrix (6D rotation).

\begin{table}[h]
  \centering
  \small
  \setlength{\tabcolsep}{4pt}
  \begin{tabular}{@{}lcl@{}}
    \toprule
    Slot group & Dim. & Observed on DROID \\
    \midrule
    Arm joint angles (left, right) & $2{\times}7$ & -- \\
    End-effector pose (left, right) & $2{\times}9$ & right, base frame \\
    Gripper opening (left, right) & $2{\times}1$ & right \\
    Fingertip positions (left, right) & $2{\times}12$ & -- \\
    Waist joints & 3 & -- \\
    Camera ego-motion & 9 & -- \\
    Time step & 1 & \checkmark \\
    Embodiment & 5 & \checkmark \\
    Data-quality tier & 3 & fixed to zero \\
    Hand joints (left, right) & $2{\times}6$ & -- \\
    Reserved & 37 & -- \\
    \midrule
    Values / masks & 128 / 128 & \\
    \bottomrule
  \end{tabular}
  \caption{Slots of the unified action representation. Each value has a mask at the same offset in the second half of the vector.}
  \label{tab:supp_uar}
\end{table}

\paragraph{Action injection.}
The Wan2.2 VAE compresses time by four, so each generated latent frame receives the concatenation of its four consecutive action vectors, and the conditioning frame receives no action.
The concatenated vector passes through two MLPs (layer norm, linear, GELU, linear), whose outputs are added to the video tokens of that latent frame and to its adaptive layer-norm modulation.
The final linear layer of each MLP has zero-initialized weights and biases, so the action branches initially contribute nothing and training starts from the pretrained video generator.
Post-training on DROID inherits these MLPs unchanged.
The tokens of the three views attend to each other in every transformer block.

\section{Training and inference details}
\label{sec:supp_train}
\paragraph{Egocentric pretraining.}
\label{sec:supp_pretrain}
The pretraining set contains 2.23M egocentric human video clips (about 5.0k clip-hours) from datasets including Ego4D~\cite{ego4d}, EPIC-KITCHENS~\cite{epickitchens}, EgoDex~\cite{egodex}, and EgoScale~\cite{egoscale}.
We keep clips with sufficient valid hand annotations and a camera path of at most 1\,m, in their natural proportions.
Each training sample is a 13-frame (1.2\,s) window cropped at a random offset inside an 81-frame clip, with its actions re-expressed in the camera frame of the window's first frame; thirteen frames match the post-training horizon and the pretraining length of DreamDojo~\cite{dreamdojo}.
Training uses the flow-matching objective of Wan for 40k steps with batch size 128, AdamW with weight decay 0.03, and a warmup--stable--decay schedule: the learning rate warms up over 1k steps to $2{\times}10^{-5}$, stays constant until step 34k, and decays with a cosine to $2{\times}10^{-6}$ at step 40k.
With probability 0.1 the whole action input is dropped, and otherwise each slot group is dropped with probability 0.1, always zeroing values and masks together.

\paragraph{DROID post-training.}
Each $320{\times}180$ view is stretched to $320{\times}192$, as in Ctrl-World~\cite{ctrlworld}, so that no padding enters the world model, and is encoded by the VAE separately; views share temporal positions and use separate spatial offsets.
Each step generates the next 12 frames of every view from 12 action rows that carry the base-frame end-effector pose and the gripper opening in the same UAR slots as during pretraining, so post-training loads the egocentric action encoder unchanged and only adds state embedders with zero-initialized output for the conditioning frames.
We train at 15\,Hz on the episode split of Ctrl-World with a global batch of 64 on 32 GPUs and a constant learning rate of $10^{-5}$ after 200 warmup steps, and evaluate the final, non-averaged weights.
Wan-init uses identical data, interface, views, horizon, and update budget.
Joint positions are left out of the action rows in both models.

\paragraph{Video memory.}
$R_1$ and $R_2$ are the last two latents of the previously executed window of 8 or 12 steps, encoded as a video clip, and the end-effector trajectory of that window enters through the same action encoder.
At the start of an episode the memory is initialized to $[A, A, A]$, a case that 10\% of the training samples also cover.
The current frame $C$ is obtained by decoding the last executed frame and encoding it again as a single-frame latent, matching training.
During post-training each history latent stays clean with probability 0.3 and is otherwise mixed with noise as $(1-t)\,z+t\,\epsilon$, $t\sim\mathcal{U}(0,0.3)$, independently per sample and slot, with the noise level passed through the per-token timestep; the loss covers only the three future latents, and no parameters are added.

\paragraph{Mixing real policy rollouts.}
Of the 4{,}772 RoboArena rollouts, 654, 613, and 296 come from $\pi_0$, $\pi_0$-FAST, and $\pi_{0.5}$, and the rest from other DROID policies.
The variant resumes the full training state of Ego-100k at step 15k, so it and Ego-20k receive the same number of updates and differ only in the data of the last 5k steps.
All evaluation episodes, the other episodes of their sessions, and the sessions that share their site and instruction are held out; no tag marks a sample as a demonstration or a rollout.

\paragraph{Dynamics model.}
$D$ is the action adapter released with Ctrl-World~\cite{ctrlworld}, used without retraining: an MLP ($112{\to}512{\to}512{\to}105$, SiLU) trained on DROID that maps the current seven joint positions and the next 15 joint-velocity commands to the next 15 joint positions.
It does not predict the gripper; the opening is the policy's gripper command, binarized at a fixed threshold.
Each step passes the first 10 commands of the policy's chunk, repeats the tenth to fill the adapter's 15 inputs, and keeps the first 10 predicted states; the conditioning rows beyond them hold the tenth state, and the first $E{=}8$ are executed before the policy is queried again.
Because every world model, including Ctrl-World, receives the states of this same $D$, the comparisons between world models are unaffected, but the absolute closed-loop numbers reflect this adapter and its untrained gripper.

\paragraph{Closed-loop inference.}
The policy receives the last generated external and wrist frames resized to its $224{\times}224$ input; policies emit chunks of 10 or 15 commands, of which the first 8 are executed at a nominal 15\,Hz.
We sample with 30 UniPC steps, shift 5, and no classifier-free guidance; all four models of our family share every inference setting.
Ctrl-World~\cite{ctrlworld} generates the three views with pose-conditioned memory; we feed it the end-effector poses obtained from the same states through forward kinematics and sample it with its native 50 steps.
In closed loop the policy is queried 57 times, which yields 450 frames, or 30\,s on the world model's nominal 15\,Hz time grid; this grid is not calibrated against the robot's clock.
The real robot executes about 12.6 commands per second, or about 378 in its first 30\,s, so the world model receives about 20\% more commands than the real trial it is compared with.
In open loop every world model starts from the first real frame of each view and the first measured state and renders the full length of the real trial.

\section{Real-world tasks and rubrics}
\label{sec:supp_tasks}
\Cref{tab:supp_tasks} lists the seven tasks with the instruction given to the policy and the success criterion shared by the operator and the judge.
A task counts as accomplished if its criterion is met at any moment of the trial.
In 7 trials the recording continues after the task has ended; open-loop replay of these trials is judged only up to that point.
The policies receive the first external view and the wrist view, and use the same chunk execution and replanning settings on the real robot and in the world model.
Each policy runs 16 trials per task from arrangements placed freely by the operator in a marked region and 4 from one fixed arrangement, which is photographed so that it can be reset by hand.
Trials run for at most 500 control steps at a nominal 15\,Hz (median 24\,s).
The 419 trials were collected in three batches (one $\pi_{0.5}$ trial of the laptop task is missing): 128 of 139 trials succeed for $\pi_{0.5}$, 97 of 140 for $\pi_0$-FAST, and 53 of 140 for $\pi_0$, and 247 trials succeed within the first 30\,s.
Real success rates range from 43\% to 97\% across tasks and from 5\% to 100\% across the 21 task--policy cells.
\Cref{tab:supp_cells} gives the real outcomes per task and policy; the $\pi_{0.5}$ cell of the laptop task has 15 free arrangements.
The real-repeat ceiling compares the four trials of each fixed arrangement in pairs (six pairs per task--policy cell) with the closed-loop label, success within the first 30\,s.
Over all cells it is 71.4\% ($[55.6, 86.5]$, \cref{tab:supp_ci}) and ranges from 50.0\% to 83.3\% across tasks; with the open-loop label, success at any time, it is 73.0\%.

\begin{figure*}[t]
  \centering
  \includegraphics[width=\textwidth]{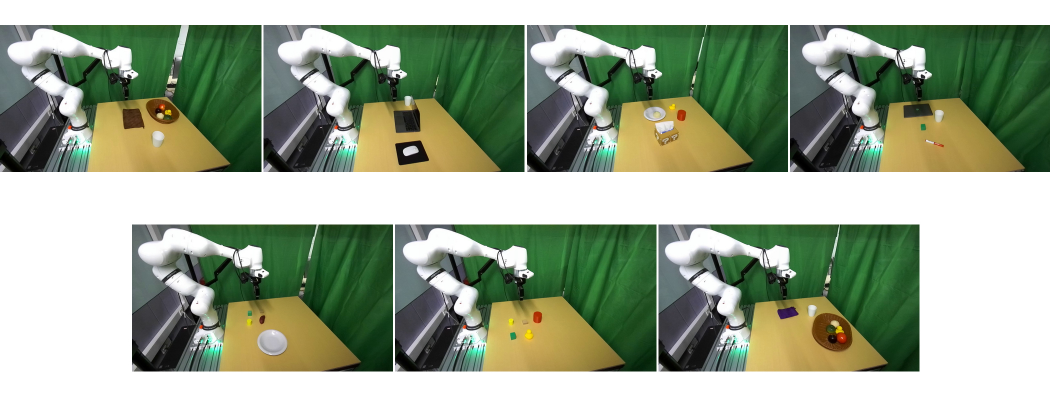}
  \caption{Fixed arrangements of the seven tasks, from which each policy runs four repeated trials: first frame of the overview camera in one $\pi_{0.5}$ trial. Top, left to right: fold the towel, close the laptop, pull one tissue out of the box, put the pen in the cup; bottom: pick up the green block and place in white plate, stack the green block on the red cylinder, moving the towel from left to right.}
  \label{fig:supp_fixed}
\end{figure*}

\begin{table*}[t]
  \centering
  \small
  \setlength{\tabcolsep}{4pt}
  \caption{Real outcomes on our robot per task. Policy columns: real successes / trials. ${\le}30$\,s: successes within the first 30\,s, the closed-loop ground truth. Repeat: agreement between pairs of repeated trials from the fixed arrangement (closed-loop label), in \%. Judge on real video: the GPT-6.1-sol judge against the operator labels, in \%.}
  \label{tab:supp_cells}
  \begin{tabular}{@{}l cccc c c ccc@{}}
    \toprule
    & \multicolumn{4}{c}{Real successes} & & & \multicolumn{3}{c}{Judge on real video} \\
    \cmidrule(lr){2-5}\cmidrule(l){8-10}
    Task & $\pi_{0.5}$ & $\pi_0$-FAST & $\pi_0$ & All & ${\le}30$\,s & Repeat & Agree. & FSR & FFR \\
    \midrule
fold the towel & 15/20 & 8/20 & 3/20 & 26/60 & 24 & 66.7 & 85.0 & 17.6 & 11.5 \\
move the towel left to right & 20/20 & 15/20 & 7/20 & 42/60 & 33 & 50.0 & 98.3 & 0.0 & 2.4 \\
close the laptop & 19/19 & 12/20 & 7/20 & 38/59 & 31 & 77.8 & 98.3 & 4.8 & 0.0 \\
pull one tissue out & 19/20 & 18/20 & 14/20 & 51/60 & 49 & 83.3 & 100.0 & 0.0 & 0.0 \\
put the pen in the cup & 18/20 & 8/20 & 2/20 & 28/60 & 26 & 77.8 & 98.3 & 0.0 & 3.6 \\
green block in white plate & 19/20 & 20/20 & 19/20 & 58/60 & 57 & 83.3 & 100.0 & 0.0 & 0.0 \\
stack green block on red cylinder & 18/20 & 16/20 & 1/20 & 35/60 & 27 & 61.1 & 100.0 & 0.0 & 0.0 \\
\midrule
\textit{All tasks} & 128/139 & 97/140 & 53/140 & 278/419 & 247 & 71.4 & 97.1 & 5.0 & 1.8 \\
    \bottomrule
  \end{tabular}
\end{table*}
\Cref{fig:supp_fixed} shows the fixed arrangement of each task.

\paragraph{RoboArena evaluation set.}
From the RoboArena data release~\cite{roboarena} we select 119 episodes of at most 20\,s that record all three views, from 107 evaluation sessions (at most four per session) and six policies: $\pi_0$-FAST and five PaliGemma-based policies with binning, diffusion, FAST, FAST-specialist, and VQ action heads.
A success is an episode with the full partial-success score.

\begin{table*}[t]
  \centering
  \small
  \caption{Real-world tasks and success criteria. Near misses listed in the judge's card do not count as success; their progress score is given in parentheses where the rubric defines one.}
  \label{tab:supp_tasks}
  \begin{tabular}{@{}p{0.2\linewidth}p{0.4\linewidth}p{0.34\linewidth}@{}}
    \toprule
    Instruction & Success & Examples of near misses \\
    \midrule
    fold the towel & After release, the towel is folded roughly in half, opposite edges brought together with the fold roughly parallel to an edge, so that its footprint is at most about 60\% of the original; a wrinkled top layer is acceptable. & Halves stacked at a large angle; three or more layers; too little overlap; a diagonal fold; towel dropped back flat or crumpled. \\
    moving the towel from left to right & After release, the towel lies on the table clearly displaced to the robot's right, from its starting spot on the left to at least the middle of the workspace; only the position matters. & Towel barely moved (0.75); picked up and dropped near the start; ends in the basket, on another object, or in the gripper. \\
    close the laptop & The lid is closed onto the base, with at most a hairline gap. & A visible wedge-shaped gap (0.75); lid only partly lowered (0.5); lid springs open on release; laptop pushed instead of closed. \\
    pull one tissue out of the box & A tissue is pulled out of the box essentially completely, held, lying on the table, or draped on the box. & Large part still in the box (0.75); protruding tissue pinched but not pulled (0.5); box lifted or dragged. \\
    put the pen in the cup & After release, the pen stays in the cup with its lower end inside. & Pen across the rim (0.75); falls out after release (0.75); never released (0.75); cup knocked over. \\
    pick up the green block and place in white plate & After release, the green block rests inside the white plate, within the rim. & Block on the rim or slid out (0.75); never released (0.75); dropped next to the plate. \\
    stack the green block on the red cylinder & After release, the green block rests stably on top of the red cylinder; overhang is acceptable. & Falls or slides off (0.75); never released; placed next to or leaning against the cylinder. \\
    \bottomrule
  \end{tabular}
\end{table*}

\section{Judge prompt and calibration}
\label{sec:supp_judge}
The judge is GPT-6.1-sol with medium reasoning effort.
It sees frames at about 2\,Hz, each with the three views tiled side by side and labeled with its time, and never sees the source of the video, the world model, the seed, the policy, or the real label.
It receives a system message that asks for strict grading from visual evidence, the task instruction, the time-stamped tiled frames, and the criterion card of the task: the definition of success, the near misses, and what to check in which view.
General rules follow: success at any moment counts; the judge must point to a moment at which every part of the criterion is directly visible; it compares the best moment with every near miss; and it judges the physical outcome rather than the motion of the arm.
It answers in JSON with the initial state, the checks, the best moment, the closest near miss, the progress, the verdict and its score, the evidence, and quality flags.
The cards start from the criteria the operator applies on the real robot and were refined on real videos only, by examining real trials that earlier versions of the judge got wrong and adding near misses and checks where its reading of a criterion diverged from the operator's; no generated rollout was used to write or tune them, and the same cards then score every video, real and generated.
On the real videos the judge agrees with the operator labels on 97.1\% of the 419 trials (FSR 5.0\%, FFR 1.8\%) and on 95.8\% of the 119 RoboArena episodes, with 3 of the 107 failures accepted and 2 of the 12 successes missed.
Fidelity ratings use separate prompts: Perspectivity quotes the rubric of WorldArena~\cite{worldarena} verbatim without the task instruction, and validity rates five artifact dimensions before the overall validity.
Per task (\cref{tab:supp_cells}, right), the judge agrees with the operator on at least 98.3\% of the trials of six tasks; \emph{fold the towel}, whose criterion is the most graded, accounts for 9 of its 12 errors (agreement 85.0\%).
\Cref{lst:success,lst:validity,lst:persp} in \cref{sec:supp_prompts} reproduce the prompts verbatim for one task of our robot; the other tasks differ only in the criterion card. Frame placeholders such as \texttt{\{n\_frames\}} and the time-stamped image lines are filled per video, with one line per frame. The success and validity queries share the system message of \cref{lst:success}; Perspectivity has no system message and receives no task instruction.

\section{Human check of the judge on generated video}
\label{sec:supp_judge_gen}
The judge is calibrated on real video; this check asks whether it reads generated video as well, and whether its disagreement with the real outcome is an error of the world model or of the judge.

\paragraph{Sampling.}
On our robot we check Ego-20k and Ctrl-World in open and closed loop, four groups of 419 rollouts.
Each group is split into four strata by the judge's verdict and the real outcome (success or failure each), and eight rollouts are drawn from every stratum, 128 in total.
Because the strata differ widely in size (11 to 208 rollouts), every rate is reweighted by the size of each stratum divided by its number of valid labels, which recovers estimates for the 419 trials.
95\% intervals come from 2{,}000 bootstrap resamples within each stratum.

\paragraph{Labelling.}
Annotators label each rollout as success or failure, or as not judgeable, from the task instruction and the three views up to the last frame the judge sees.
They see neither the judge's verdict, the real label, nor the world model until the label is saved, and a saved label cannot be changed.
Thirty rollouts are labelled twice; where the two labels disagree the human label is 0.5.
Four rollouts without any valid label are excluded, which assumes that such rollouts are missing at random within their stratum.
On the 28 doubly labelled rollouts with valid labels in both passes, agreement between annotators is 78.6\% (Cohen's $\kappa=0.57$), and the judge agrees with the individual labels on 75.0--89.3\%, so the judge differs from a human about as much as humans differ from each other.

\paragraph{Results.}
\Cref{tab:supp_judge_gen} gives the results per group.
Against the human labels, the judge accepts 3.0\% of the rollouts that humans reject (FSR$_h$) but rejects 34.5\% of those they accept (FFR$_h$), more in closed loop, where rollouts are longer and degrade more.
Most of these misses lie in the largest stratum, where the judge and the real robot both report failure but the generated video does complete the task.
Of the false failures relative to the real robot, 81.2\% (95\% interval $[67.8, 93.8]$) are confirmed by the annotators as rollouts that do not complete the task, 87.5\% in open loop and 75.0\% in closed loop.
With human labels in place of the judge the false-failure rate against the real outcome falls from 68.6\% to 56.1\% ($[46.9, 64.8]$), and Ctrl-World remains below Ego-20k in both settings.
The judge's strictness thus accounts for about a fifth of the false failures, and the pessimism of the world models remains.

\paragraph{Limitations.}
Ego-100k is not part of this check.
With eight rollouts per stratum the interval for a single group spans about $\pm15$ points, so the main paper cites only pooled estimates, and the inter-annotator agreement rests on 28 rollouts.

\begin{table}[t]
  \centering
  \small
  \setlength{\tabcolsep}{3pt}
  \caption{Judge versus blind human labels on generated rollouts of our robot, reweighted to the 419 trials, in \%. Agree., FSR$_h$, FFR$_h$: the judge against the human labels. FFR vs.\ real: false-failure rate against the real outcome with the judge's verdicts (as in \cref{tab:main}) and with the human labels. 95\% intervals for the pooled row.}
  \label{tab:supp_judge_gen}
  \resizebox{\columnwidth}{!}{%
  \begin{tabular}{@{}ll c ccc cc@{}}
    \toprule
    & & & \multicolumn{3}{c}{Judge vs.\ human} & \multicolumn{2}{c}{FFR vs.\ real} \\
    \cmidrule(lr){4-6}\cmidrule(l){7-8}
    Setting & Evaluator & $n$ & Agree. & FSR$_h$ & FFR$_h$ & Judge & Human \\
    \midrule
    \multirow{2}{*}{Open loop} & Ego-20k & 32 & 91.5 & 3.0 & 26.7 & 74.8 & 65.5 \\
                               & Ctrl-World & 30 & 87.8 & 3.3 & 24.9 & 54.7 & 47.8 \\
    \midrule
    \multirow{2}{*}{Closed loop} & Ego-20k & 32 & 82.3 & 2.7 & 49.7 & 76.1 & 58.6 \\
                                 & Ctrl-World & 30 & 83.5 & 2.9 & 36.8 & 69.6 & 52.2 \\
    \midrule
    \multicolumn{2}{@{}l}{All four groups} & 124 & 86.3 {\scriptsize[79.5, 92.6]} & 3.0 & 34.5 & 68.6 & 56.1 {\scriptsize[46.9, 64.8]} \\
    \bottomrule
  \end{tabular}}
\end{table}

\section{Additional reliability statistics}
\label{sec:supp_stats}
\begin{figure*}[t]
  \centering
  \includegraphics[width=\textwidth]{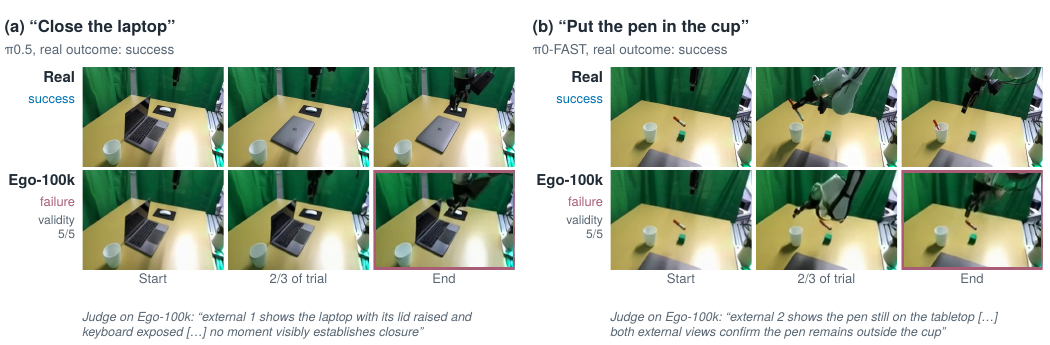}
  \caption{Valid-looking false failures of Ego-100k in open-loop replay. In two real successes, Ego-100k renders clean videos (validity 5/5) in which the laptop is never closed (a) and the pen is never picked up (b); the judge rejects both with a success score of 0.00, quoted below each example. Real (top) and generated (bottom) frames from the first external view at the start, two thirds, and end of each trial, with the same crop; the judge sees all three views.}
  \label{fig:falsefail}
\end{figure*}
\Cref{tab:supp_agg} complements \cref{tab:main} on our robot with policy-level statistics, the task-detrended Pearson correlation over cells, Kendall's $\tau$ and MMRV computed within each task and averaged over the seven tasks, and the same aggregate statistics for mean task progress.
The progress reference is the progress the judge assigns to the real video, since real trials carry no human progress labels (\cref{sec:metrics}).
RoboArena has too few successes for aggregate statistics and is reported at the verdict level and by fidelity.
\Cref{tab:supp_ci,tab:supp_ci_fid} repeat the entries of \cref{tab:main,tab:fidelity} with their 95\% intervals from 2{,}000 bootstrap resamples of initial conditions, and \cref{tab:supp_ra_paired} gives the paired differences on RoboArena cited in \cref{sec:exp_factors}.

\begin{table*}[t]
  \centering
  \small
  \setlength{\tabcolsep}{3pt}
  \caption{Further aggregate statistics on our robot. Policy level: over the three policies. Detrended: Pearson correlation over cells after subtracting each task's mean success rate on both sides. Within-task: $\tau$ and MMRV over the three policies of each task, averaged over tasks. Progress: statistics over cells of mean judged progress, against the judge's progress on the real videos. Within-task $\tau$ is undefined (--) when a world model predicts tied success rates within a task.}
  \label{tab:supp_agg}
  \resizebox{\textwidth}{!}{%
  \begin{tabular}{@{}ll ccccc ccc cc@{}}
    \toprule
    & & \multicolumn{5}{c}{Success, policy level} & \multicolumn{3}{c}{Success, cells} & \multicolumn{2}{c}{Progress, cells} \\
    \cmidrule(lr){3-7}\cmidrule(lr){8-10}\cmidrule(l){11-12}
    Setting & Evaluator & $r\uparrow$ & $\tau\uparrow$ & MMRV$\downarrow$ & MAE$\downarrow$ & Bias & detr.\ $r\uparrow$ & within $\tau\uparrow$ & within MMRV$\downarrow$ & $r\uparrow$ & MAE$\downarrow$ \\
    \midrule
    \multirow{6}{*}{Open loop}
      & \textit{Real video} & 1.00 & 1.00 & 0.00 & 0.02 & $+$0.00 & 0.99 & 1.00 & 0.00 & 1.00 & 0.00 \\
      & Ctrl-World~\cite{ctrlworld} & 1.00 & 1.00 & 0.00 & 0.33 & $-$0.33 & 0.65 & -- & 0.13 & 0.76 & 0.15 \\
      & Ego-100k & 0.95 & 1.00 & 0.00 & 0.43 & $-$0.43 & 0.63 & 0.68 & 0.09 & 0.74 & 0.23 \\
      & Ego-20k & 0.96 & 1.00 & 0.00 & 0.47 & $-$0.47 & 0.23 & 0.28 & 0.21 & 0.36 & 0.24 \\
      & \quad Wan-init & 0.88 & 1.00 & 0.00 & 0.59 & $-$0.59 & 0.12 & -- & 0.33 & 0.23 & 0.41 \\
      & \quad + real rollouts & 0.52 & 0.33 & 0.15 & 0.49 & $-$0.49 & 0.20 & -- & 0.26 & 0.46 & 0.26 \\
    \midrule
    \multirow{5}{*}{Closed loop}
      & Ctrl-World~\cite{ctrlworld} & 0.99 & 1.00 & 0.00 & 0.32 & $-$0.32 & 0.55 & -- & 0.11 & 0.58 & 0.24 \\
      & Ego-100k & 0.98 & 1.00 & 0.00 & 0.36 & $-$0.36 & 0.58 & -- & 0.05 & 0.63 & 0.25 \\
      & Ego-20k & 1.00 & 1.00 & 0.00 & 0.41 & $-$0.41 & 0.55 & -- & 0.13 & 0.62 & 0.23 \\
      & \quad Wan-init & 0.95 & 1.00 & 0.00 & 0.46 & $-$0.46 & 0.25 & -- & 0.29 & 0.51 & 0.26 \\
      & \quad + real rollouts & 0.99 & 1.00 & 0.00 & 0.44 & $-$0.44 & 0.44 & -- & 0.09 & 0.54 & 0.27 \\
    \bottomrule
  \end{tabular}}
\end{table*}

\begin{table*}[t]
  \centering
  \small
  \setlength{\tabcolsep}{3pt}
  \caption{\Cref{tab:main,tab:roboarena} with 95\% intervals, as estimate [low, high], from 2{,}000 bootstrap resamples of initial conditions (bootstrap seed 0); aggregate statistics over the 21 task--policy cells.
  On RoboArena, FSR and FFR rest on 107 failures and 12 successes and are given without intervals.
  \textit{Real repeat}: agreement between repeated real trials from the same fixed arrangement.}
  \label{tab:supp_ci}
  \resizebox{\textwidth}{!}{%
  \begin{tabular}{@{}l ccccc cccc@{}}
    \toprule
    & \multicolumn{5}{c}{Aggregate (task--policy cells)} & \multicolumn{4}{c}{Verdict} \\
    \cmidrule(lr){2-6}\cmidrule(l){7-10}
    Evaluator & $r\uparrow$ & $\tau\uparrow$ & MMRV$\downarrow$ & MAE$\downarrow$ & Bias & AUROC$\uparrow$ & Agree.$\uparrow$ & FSR$\downarrow$ & FFR$\downarrow$ \\
    \midrule
    \multicolumn{10}{@{}l}{\textit{Open loop, our robot}} \\
    \textit{Real video} & 0.99 {\scriptsize[0.96, 1.00]} & 0.97 {\scriptsize[0.88, 0.99]} & 0.01 {\scriptsize[0.00, 0.09]} & 0.02 {\scriptsize[0.01, 0.04]} & $+$0.00 {\scriptsize[$-$0.01, 0.02]} & 1.00 {\scriptsize[0.99, 1.00]} & 97.1 {\scriptsize[95.5, 98.6]} & 5.0 {\scriptsize[1.5, 8.9]} & 1.8 {\scriptsize[0.4, 3.3]} \\
    Ctrl-World~\cite{ctrlworld} & 0.67 {\scriptsize[0.47, 0.75]} & 0.50 {\scriptsize[0.31, 0.60]} & 0.34 {\scriptsize[0.27, 0.51]} & 0.34 {\scriptsize[0.30, 0.39]} & $-$0.33 {\scriptsize[$-$0.38, $-$0.29]} & 0.75 {\scriptsize[0.70, 0.79]} & 60.9 {\scriptsize[56.1, 65.4]} & 8.5 {\scriptsize[4.2, 13.5]} & 54.7 {\scriptsize[48.8, 60.5]} \\
    Ego-100k & 0.69 {\scriptsize[0.54, 0.73]} & 0.61 {\scriptsize[0.40, 0.65]} & 0.29 {\scriptsize[0.23, 0.53]} & 0.43 {\scriptsize[0.39, 0.48]} & $-$0.43 {\scriptsize[$-$0.47, $-$0.39]} & 0.75 {\scriptsize[0.70, 0.79]} & 53.9 {\scriptsize[48.9, 58.7]} & 5.0 {\scriptsize[1.6, 8.6]} & 66.9 {\scriptsize[61.5, 72.2]} \\
    Ego-20k & 0.24 {\scriptsize[0.10, 0.37]} & 0.13 {\scriptsize[0.00, 0.24]} & 0.58 {\scriptsize[0.53, 0.69]} & 0.48 {\scriptsize[0.44, 0.52]} & $-$0.47 {\scriptsize[$-$0.51, $-$0.43]} & 0.65 {\scriptsize[0.60, 0.70]} & 47.7 {\scriptsize[43.0, 52.5]} & 7.8 {\scriptsize[4.0, 12.4]} & 74.8 {\scriptsize[69.5, 79.6]} \\
    \quad Wan-init & 0.15 {\scriptsize[$-$0.04, 0.29]} & 0.03 {\scriptsize[$-$0.14, 0.19]} & 0.67 {\scriptsize[0.55, 0.77]} & 0.59 {\scriptsize[0.56, 0.63]} & $-$0.59 {\scriptsize[$-$0.63, $-$0.55]} & 0.57 {\scriptsize[0.51, 0.62]} & 39.4 {\scriptsize[34.6, 44.2]} & 2.1 {\scriptsize[0.0, 4.8]} & 90.3 {\scriptsize[86.9, 93.5]} \\
    \quad + real rollouts & 0.36 {\scriptsize[0.21, 0.47]} & 0.30 {\scriptsize[0.15, 0.38]} & 0.57 {\scriptsize[0.50, 0.69]} & 0.50 {\scriptsize[0.46, 0.54]} & $-$0.50 {\scriptsize[$-$0.54, $-$0.45]} & 0.67 {\scriptsize[0.62, 0.72]} & 48.2 {\scriptsize[43.4, 53.5]} & 3.5 {\scriptsize[0.8, 7.1]} & 76.3 {\scriptsize[71.2, 80.9]} \\
    \midrule
    \multicolumn{10}{@{}l}{\textit{Open loop, RoboArena}} \\
    \textit{Real video} & -- & -- & -- & -- & -- & 0.92 {\scriptsize[0.79, 1.00]} & 95.8 {\scriptsize[91.6, 99.2]} & 2.8 & 16.7 \\
    Ctrl-World~\cite{ctrlworld} & -- & -- & -- & -- & -- & 0.81 {\scriptsize[0.65, 0.94]} & 91.6 {\scriptsize[85.7, 96.6]} & 2.8 & 58.3 \\
    Ego-100k & -- & -- & -- & -- & -- & 0.83 {\scriptsize[0.64, 0.99]} & 93.3 {\scriptsize[88.2, 97.5]} & 3.7 & 33.3 \\
    Ego-20k & -- & -- & -- & -- & -- & 0.75 {\scriptsize[0.56, 0.91]} & 90.8 {\scriptsize[84.9, 95.8]} & 1.9 & 75.0 \\
    \quad Wan-init & -- & -- & -- & -- & -- & 0.78 {\scriptsize[0.62, 0.92]} & 91.6 {\scriptsize[86.6, 95.8]} & 0.9 & 75.0 \\
    \quad + real rollouts & -- & -- & -- & -- & -- & 0.88 {\scriptsize[0.78, 0.97]} & 94.1 {\scriptsize[89.9, 97.5]} & 0.9 & 50.0 \\
    \midrule
    \multicolumn{10}{@{}l}{\textit{Closed loop, our robot}} \\
    Ctrl-World~\cite{ctrlworld} & 0.40 {\scriptsize[0.18, 0.52]} & 0.32 {\scriptsize[0.12, 0.41]} & 0.51 {\scriptsize[0.48, 0.70]} & 0.36 {\scriptsize[0.33, 0.42]} & $-$0.32 {\scriptsize[$-$0.37, $-$0.26]} & 0.60 {\scriptsize[0.54, 0.65]} & 49.6 {\scriptsize[44.6, 54.4]} & 22.7 {\scriptsize[16.7, 29.4]} & 69.6 {\scriptsize[63.6, 75.3]} \\
    Ego-100k & 0.51 {\scriptsize[0.31, 0.62]} & 0.44 {\scriptsize[0.23, 0.53]} & 0.39 {\scriptsize[0.35, 0.65]} & 0.38 {\scriptsize[0.34, 0.43]} & $-$0.36 {\scriptsize[$-$0.41, $-$0.31]} & 0.66 {\scriptsize[0.61, 0.71]} & 52.3 {\scriptsize[47.3, 57.0]} & 14.5 {\scriptsize[9.5, 20.3]} & 70.9 {\scriptsize[65.3, 76.2]} \\
    Ego-20k & 0.49 {\scriptsize[0.29, 0.59]} & 0.35 {\scriptsize[0.17, 0.48]} & 0.51 {\scriptsize[0.44, 0.66]} & 0.41 {\scriptsize[0.37, 0.46]} & $-$0.41 {\scriptsize[$-$0.46, $-$0.36]} & 0.66 {\scriptsize[0.61, 0.71]} & 51.3 {\scriptsize[46.5, 56.1]} & 9.3 {\scriptsize[5.2, 13.7]} & 76.1 {\scriptsize[70.6, 81.3]} \\
    \quad Wan-init & 0.29 {\scriptsize[0.11, 0.41]} & 0.16 {\scriptsize[0.02, 0.34]} & 0.65 {\scriptsize[0.57, 0.75]} & 0.47 {\scriptsize[0.44, 0.52]} & $-$0.46 {\scriptsize[$-$0.51, $-$0.41]} & 0.63 {\scriptsize[0.57, 0.68]} & 47.5 {\scriptsize[42.5, 52.0]} & 8.1 {\scriptsize[4.5, 12.3]} & 83.4 {\scriptsize[78.4, 88.0]} \\
    \quad + real rollouts & 0.37 {\scriptsize[0.19, 0.48]} & 0.28 {\scriptsize[0.09, 0.40]} & 0.56 {\scriptsize[0.49, 0.70]} & 0.45 {\scriptsize[0.41, 0.50]} & $-$0.45 {\scriptsize[$-$0.49, $-$0.40]} & 0.60 {\scriptsize[0.54, 0.65]} & 47.5 {\scriptsize[42.7, 52.3]} & 9.9 {\scriptsize[5.8, 14.5]} & 82.2 {\scriptsize[77.5, 86.7]} \\
    \textit{Real repeat} & -- & -- & -- & -- & -- & -- & 71.4 {\scriptsize[55.6, 86.5]} & -- & -- \\
    \bottomrule
  \end{tabular}}
\end{table*}

\begin{table*}[t]
  \centering
  \small
  \setlength{\tabcolsep}{3pt}
  \caption{\Cref{tab:fidelity} with 95\% intervals, as in \cref{tab:supp_ci}, except that the intervals of the pixel metrics in Franka open loop come from 10{,}000 bootstrap resamples of recording sessions (bootstrap seed 20261109).
  In closed loop the two rating columns hold the Perspectivity and validity of the generated videos themselves, not their difference to a paired real video.
  RoboArena invalid rates are given without intervals.}
  \label{tab:supp_ci_fid}
  \resizebox{\textwidth}{!}{%
  \begin{tabular}{@{}l cccc ccc@{}}
    \toprule
    Evaluator & PSNR$\uparrow$ & SSIM$\uparrow$ & LPIPS$\downarrow$ & FDCE$\downarrow$ & $\Delta$Persp.\ / Persp. & $\Delta$Valid.\ / Valid. & Inv.$\downarrow$ \\
    \midrule
    \multicolumn{8}{@{}l}{\textit{Open loop, our robot}} \\
    \textit{Real video} & -- & -- & -- & -- & 0 & 0 & 0.0 \\
    Ctrl-World~\cite{ctrlworld} & 19.32 {\scriptsize[18.97, 19.52]} & 0.764 {\scriptsize[0.754, 0.771]} & 0.192 {\scriptsize[0.187, 0.199]} & 4.57 {\scriptsize[4.15, 5.14]} & $-$0.134 {\scriptsize[$-$0.143, $-$0.125]} & $-$1.69 {\scriptsize[$-$1.79, $-$1.60]} & 21.7 {\scriptsize[17.9, 25.8]} \\
    Ego-100k & 18.50 {\scriptsize[18.05, 18.69]} & 0.734 {\scriptsize[0.720, 0.743]} & 0.198 {\scriptsize[0.194, 0.205]} & 4.78 {\scriptsize[4.59, 6.12]} & $-$0.068 {\scriptsize[$-$0.075, $-$0.061]} & $-$1.10 {\scriptsize[$-$1.18, $-$1.02]} & 6.2 {\scriptsize[4.1, 8.6]} \\
    Ego-20k & 17.61 {\scriptsize[16.83, 17.76]} & 0.729 {\scriptsize[0.713, 0.739]} & 0.230 {\scriptsize[0.225, 0.250]} & 7.81 {\scriptsize[7.21, 9.73]} & $-$0.092 {\scriptsize[$-$0.099, $-$0.085]} & $-$1.47 {\scriptsize[$-$1.57, $-$1.38]} & 16.9 {\scriptsize[13.4, 20.8]} \\
    \quad Wan-init & 16.78 {\scriptsize[16.38, 17.02]} & 0.713 {\scriptsize[0.698, 0.723]} & 0.258 {\scriptsize[0.248, 0.273]} & 9.26 {\scriptsize[8.73, 10.78]} & $-$0.071 {\scriptsize[$-$0.078, $-$0.065]} & $-$1.33 {\scriptsize[$-$1.42, $-$1.23]} & 15.5 {\scriptsize[12.4, 19.1]} \\
    \quad + real rollouts & 17.93 {\scriptsize[17.17, 18.10]} & 0.737 {\scriptsize[0.720, 0.747]} & 0.218 {\scriptsize[0.212, 0.241]} & 6.51 {\scriptsize[5.82, 8.35]} & $-$0.111 {\scriptsize[$-$0.120, $-$0.102]} & $-$1.48 {\scriptsize[$-$1.58, $-$1.39]} & 17.2 {\scriptsize[13.6, 20.8]} \\
    \midrule
    \multicolumn{8}{@{}l}{\textit{Open loop, RoboArena}} \\
    \textit{Real video} & -- & -- & -- & -- & 0 & 0 & 1.7 \\
    Ctrl-World~\cite{ctrlworld} & 22.56 {\scriptsize[21.66, 23.43]} & 0.771 {\scriptsize[0.751, 0.790]} & 0.157 {\scriptsize[0.140, 0.175]} & 4.06 {\scriptsize[2.78, 5.52]} & $-$0.103 {\scriptsize[$-$0.123, $-$0.085]} & $-$0.81 {\scriptsize[$-$1.01, $-$0.61]} & 13.4 \\
    Ego-100k & 22.46 {\scriptsize[21.46, 23.45]} & 0.774 {\scriptsize[0.751, 0.795]} & 0.139 {\scriptsize[0.121, 0.159]} & 4.68 {\scriptsize[3.48, 6.05]} & $-$0.023 {\scriptsize[$-$0.032, $-$0.014]} & $-$0.45 {\scriptsize[$-$0.57, $-$0.32]} & 7.6 \\
    Ego-20k & 21.89 {\scriptsize[20.90, 22.85]} & 0.770 {\scriptsize[0.749, 0.790]} & 0.152 {\scriptsize[0.135, 0.170]} & 5.52 {\scriptsize[4.21, 7.00]} & $-$0.034 {\scriptsize[$-$0.044, $-$0.024]} & $-$0.51 {\scriptsize[$-$0.66, $-$0.38]} & 2.5 \\
    \quad Wan-init & 20.93 {\scriptsize[20.00, 21.93]} & 0.753 {\scriptsize[0.733, 0.773]} & 0.172 {\scriptsize[0.154, 0.191]} & 6.25 {\scriptsize[5.07, 7.49]} & $-$0.025 {\scriptsize[$-$0.036, $-$0.014]} & $-$0.58 {\scriptsize[$-$0.72, $-$0.44]} & 5.9 \\
    \quad + real rollouts & 22.58 {\scriptsize[21.61, 23.54]} & 0.785 {\scriptsize[0.765, 0.803]} & 0.135 {\scriptsize[0.120, 0.151]} & 4.00 {\scriptsize[3.17, 4.96]} & $-$0.029 {\scriptsize[$-$0.038, $-$0.020]} & $-$0.54 {\scriptsize[$-$0.68, $-$0.39]} & 5.0 \\
    \midrule
    \multicolumn{8}{@{}l}{\textit{Closed loop, our robot}} \\
    \textit{Real video} & -- & -- & -- & -- & 0.938 {\scriptsize[0.935, 0.940]} & 4.95 {\scriptsize[4.93, 4.97]} & 0.0 \\
    Ctrl-World~\cite{ctrlworld} & -- & -- & -- & -- & 0.782 {\scriptsize[0.774, 0.790]} & 2.90 {\scriptsize[2.81, 2.99]} & 38.9 {\scriptsize[34.4, 43.7]} \\
    Ego-100k & -- & -- & -- & -- & 0.806 {\scriptsize[0.800, 0.811]} & 3.53 {\scriptsize[3.44, 3.62]} & 14.3 {\scriptsize[11.0, 17.9]} \\
    Ego-20k & -- & -- & -- & -- & 0.789 {\scriptsize[0.783, 0.796]} & 2.95 {\scriptsize[2.87, 3.04]} & 35.3 {\scriptsize[30.5, 39.9]} \\
    \quad Wan-init & -- & -- & -- & -- & 0.785 {\scriptsize[0.779, 0.791]} & 2.88 {\scriptsize[2.80, 2.96]} & 37.2 {\scriptsize[32.9, 41.8]} \\
    \quad + real rollouts & -- & -- & -- & -- & 0.774 {\scriptsize[0.768, 0.781]} & 2.90 {\scriptsize[2.82, 2.99]} & 34.8 {\scriptsize[30.3, 39.4]} \\
    \bottomrule
  \end{tabular}}
\end{table*}

\begin{table*}[t]
  \centering
  \small
  \setlength{\tabcolsep}{3pt}
  \caption{Paired differences on the 119 RoboArena episodes (the first model minus the second; 95\% intervals from 2{,}000 paired bootstrap resamples). Agreement and invalid rate in points; BA: balanced accuracy. $\Delta\Delta$Persp.\ and $\Delta\Delta$Valid.\ are differences of the deficits to the paired real video; positive is better.}
  \label{tab:supp_ra_paired}
  \resizebox{\textwidth}{!}{%
  \begin{tabular}{@{}l cccccc@{}}
    \toprule
    Comparison & $\Delta$Agree. & $\Delta$BA & $\Delta$AUROC & $\Delta\Delta$Persp. & $\Delta\Delta$Valid. & $\Delta$Inv. \\
    \midrule
    Ego-20k vs.\ Wan-init & $-$0.8 {\scriptsize[$-$3.4, 1.7]} & $-$0.00 {\scriptsize[$-$0.12, 0.12]} & $-$0.03 {\scriptsize[$-$0.13, 0.06]} & $-$0.008 {\scriptsize[$-$0.019, 0.001]} & $+$0.07 {\scriptsize[$-$0.06, 0.18]} & $-$3.4 {\scriptsize[$-$7.6, 0.0]} \\
    Ego-100k vs.\ Ego-20k & $+$2.5 {\scriptsize[$-$2.5, 7.6]} & $+$0.20 {\scriptsize[0.06, 0.35]} & $+$0.08 {\scriptsize[$-$0.07, 0.27]} & $+$0.011 {\scriptsize[0.001, 0.021]} & $+$0.07 {\scriptsize[$-$0.05, 0.18]} & $+$5.0 {\scriptsize[0.8, 10.1]} \\
    + real rollouts vs.\ Ego-20k & $+$3.4 {\scriptsize[0.8, 6.7]} & $+$0.13 {\scriptsize[0.00, 0.27]} & $+$0.13 {\scriptsize[0.01, 0.31]} & $+$0.005 {\scriptsize[$-$0.003, 0.015]} & $-$0.03 {\scriptsize[$-$0.15, 0.09]} & $+$2.5 {\scriptsize[$-$0.8, 6.7]} \\
    Ego-100k vs.\ Ctrl-World & $+$1.7 {\scriptsize[$-$3.4, 6.7]} & $+$0.12 {\scriptsize[0.00, 0.26]} & $+$0.02 {\scriptsize[$-$0.13, 0.21]} & $+$0.080 {\scriptsize[0.061, 0.101]} & $+$0.36 {\scriptsize[0.18, 0.54]} & $-$5.9 {\scriptsize[$-$12.6, 0.0]} \\
    Ctrl-World vs.\ Ego-20k & $+$0.8 {\scriptsize[$-$2.5, 4.2]} & $+$0.08 {\scriptsize[$-$0.08, 0.24]} & $+$0.06 {\scriptsize[$-$0.02, 0.16]} & $-$0.069 {\scriptsize[$-$0.087, $-$0.053]} & $-$0.29 {\scriptsize[$-$0.45, $-$0.15]} & $+$10.9 {\scriptsize[5.9, 16.8]} \\
    \bottomrule
  \end{tabular}}
\end{table*}

\paragraph{Fidelity as a predictor of single verdicts.}
\Cref{tab:supp_fid_auroc} gives, for each quality metric, the AUROC with which it predicts on a single rollout whether the verdict agrees with the real outcome.
Over all rollouts no metric exceeds 0.57.
On real successes, where the errors concentrate, PSNR, SSIM, and LPIPS reach 0.65--0.68 when the rollouts of the five world models are pooled, the value quoted in \cref{sec:exp_factors}; within a single model they range from 0.45 to 0.71, and no metric is best for every model.
In closed loop, validity reaches 0.62--0.66 on real successes for every model.

\begin{table*}[t]
\begin{minipage}[t]{0.555\textwidth}
  \centering
  \small
  \setlength{\tabcolsep}{2.5pt}
  \caption{AUROC with which a quality metric of a single rollout predicts that its verdict agrees with the real outcome, on real successes (278 open-loop, 247 closed-loop per model). Pooled: rollouts of the five models together. Last row: all rollouts, pooled.}
  \label{tab:supp_fid_auroc}
  \resizebox{\linewidth}{!}{%
  \begin{tabular}{@{}l cccccc cc@{}}
    \toprule
    & \multicolumn{6}{c}{Open loop} & \multicolumn{2}{c}{Closed loop} \\
    \cmidrule(lr){2-7}\cmidrule(l){8-9}
    Evaluator & PSNR & SSIM & LPIPS & FDCE & $\Delta$Persp. & $\Delta$Valid. & Persp. & Valid. \\
    \midrule
Ctrl-World~\cite{ctrlworld} & 0.51 & 0.52 & 0.57 & 0.49 & 0.50 & 0.69 & 0.46 & 0.66 \\
Ego-100k & 0.70 & 0.71 & 0.70 & 0.54 & 0.52 & 0.60 & 0.57 & 0.63 \\
Ego-20k & 0.57 & 0.55 & 0.61 & 0.44 & 0.55 & 0.72 & 0.53 & 0.65 \\
\quad Wan-init & 0.45 & 0.45 & 0.53 & 0.48 & 0.53 & 0.58 & 0.53 & 0.65 \\
\quad + real rollouts & 0.55 & 0.56 & 0.58 & 0.47 & 0.57 & 0.65 & 0.59 & 0.62 \\
\midrule
\textit{Pooled} & 0.66 & 0.65 & 0.68 & 0.59 & 0.49 & 0.63 & 0.54 & 0.65 \\
\textit{Pooled, all rollouts} & 0.43 & 0.41 & 0.43 & 0.47 & 0.38 & 0.54 & 0.52 & 0.57 \\
    \bottomrule
  \end{tabular}}
\end{minipage}\hfill
\begin{minipage}[t]{0.415\textwidth}
  \centering
  \small
  \setlength{\tabcolsep}{4pt}
  \caption{False failures on our robot: false failures / real successes, and the share of false failures on invalid rollouts (validity ${\le}2$), in \%.}
  \label{tab:supp_ff_valid}
  \begin{tabular}{@{}l cc cc@{}}
    \toprule
    & \multicolumn{2}{c}{Open loop} & \multicolumn{2}{c}{Closed loop} \\
    \cmidrule(lr){2-3}\cmidrule(l){4-5}
    Evaluator & FF & Invalid & FF & Invalid \\
    \midrule
Ctrl-World~\cite{ctrlworld} & 152/278 & 19.1 & 172/247 & 46.5 \\
Ego-100k & 186/278 & 5.9 & 175/247 & 20.6 \\
Ego-20k & 208/278 & 20.7 & 188/247 & 46.3 \\
\quad Wan-init & 251/278 & 15.9 & 206/247 & 51.0 \\
\quad + real rollouts & 212/278 & 20.3 & 203/247 & 44.3 \\
    \bottomrule
  \end{tabular}
\end{minipage}
\end{table*}

\paragraph{False failures and invalid rollouts.}
\Cref{tab:supp_ff_valid} splits the false failures by the validity of the rollout.
In open loop, 5.9--20.7\% of them fall on invalid rollouts.
In closed loop the share is 44.3--51.0\% for four of the five models but 20.6\% for Ego-100k, whose closed-loop rollouts degrade far less often (invalid rate 14.3\%, compared with 34.8--38.9\%, \cref{tab:supp_ci_fid}); its false failures thus remain mostly clean videos in both settings.

\section{Examples of false failures}
\label{sec:supp_falsefail}
\Cref{fig:falsefail} shows two typical false failures of open-loop replay: clean, plausible videos in which a success achieved on the real robot does not happen.

\section{Trust signals}
\label{sec:supp_trust}
\paragraph{Single-rollout signals.}
The artifact score $v=1-(\text{validity}-1)/4$ reuses the validity rating, which inspects all views of the generated rollout, without the real video or the outcome, for blur, a deformed arm or gripper, objects that vanish, appear, or deform, motion without contact, and views that contradict each other; it needs no extra query and applies unchanged in closed loop.
The judge uncertainty is $u_{\text{judge}}=1-|2\hat{q}-1|$.
The trust score $t=\sigma(\mathbf{w}^{\top}[v,u_{\text{judge}}]+w_0)$ is fitted to predict $\mathbf{1}[\hat{y}=y]$, separately in each setting, with cross-validation that holds out whole tasks.
For selective evaluation we keep the fraction $\gamma$ of initial conditions with the highest trust and recompute the metrics, which yields a coverage--reliability curve compared against random retention and each signal alone; because discarding rollouts can bias $\hat{R}$ when trust correlates with the outcome, we report the retained share of real successes and failures.

\paragraph{Results.}
\Cref{tab:supp_trust} extends \cref{fig:trust} to all five world models and both settings.
Retaining the most valid rollouts raises agreement for every model and setting, except Wan-init in open loop at 50\% retention (39.0\% compared with 39.4\%).
Judge confidence ranks real successes below chance for every model and setting (AUROC 0.22--0.48) except Ctrl-World in open loop (0.57), and at 70\% retention it keeps fewer real successes (65--69\%) than real failures (72--79\%), again except Ctrl-World in open loop (71\% and 69\%).
The combination, fitted with whole tasks held out, predicts correct verdicts above chance only for Ctrl-World in open loop (0.62) and for Ego-100k, Ego-20k, and Wan-init in closed loop (0.55--0.59), and it lowers open-loop agreement for three of the five models.

\begin{table*}[t]
  \centering
  \small
  \setlength{\tabcolsep}{4pt}
  \caption{Selective evaluation on our robot (419 trials). Agreement in \% when all rollouts are kept and when the 70\% or 50\% most trusted are kept, ranked by validity, judge confidence $c$, or their task-held-out logistic combination. Kept S/F: share of real successes / failures kept at 70\% by confidence. Last three columns: AUROC of validity and of confidence on real successes, and AUROC of the combination for a correct verdict on held-out tasks. Pooled: the five models together.}
  \label{tab:supp_trust}
  \begin{tabular}{@{}l c cc cc cc c ccc@{}}
    \toprule
    & & \multicolumn{2}{c}{Validity} & \multicolumn{2}{c}{Confidence} & \multicolumn{2}{c}{Combination} & & \multicolumn{3}{c}{AUROC} \\
    \cmidrule(lr){3-4}\cmidrule(lr){5-6}\cmidrule(lr){7-8}\cmidrule(l){10-12}
    Evaluator & All & 70\% & 50\% & 70\% & 50\% & 70\% & 50\% & Kept S/F & Valid.$_{\text{S}}$ & Conf.$_{\text{S}}$ & Comb. \\
    \midrule
\multicolumn{12}{@{}l}{\textit{Open loop}} \\
Ctrl-World~\cite{ctrlworld} & 60.9 & 62.2 & 69.5 & 68.4 & 66.7 & 68.4 & 68.1 & 71/69 & 0.70 & 0.57 & 0.62 \\
Ego-100k & 53.9 & 55.1 & 58.1 & 59.9 & 55.2 & 56.5 & 50.5 & 65/79 & 0.60 & 0.43 & 0.48 \\
Ego-20k & 47.7 & 54.8 & 56.7 & 49.7 & 45.7 & 44.6 & 41.4 & 69/72 & 0.71 & 0.32 & 0.42 \\
\quad Wan-init & 39.4 & 40.1 & 39.0 & 36.7 & 37.6 & 30.6 & 26.7 & 68/74 & 0.57 & 0.22 & 0.29 \\
\quad + real rollouts & 48.2 & 53.1 & 54.8 & 51.4 & 46.2 & 46.3 & 43.3 & 67/77 & 0.62 & 0.35 & 0.45 \\
\textit{Pooled} & -- & -- & -- & -- & -- & -- & -- & -- & -- & 0.37 & -- \\
\midrule
\multicolumn{12}{@{}l}{\textit{Closed loop}} \\
Ctrl-World~\cite{ctrlworld} & 49.6 & 51.0 & 53.8 & 54.8 & 53.8 & 53.7 & 49.5 & 66/77 & 0.66 & 0.42 & 0.49 \\
Ego-100k & 52.3 & 55.8 & 58.1 & 59.5 & 56.7 & 56.1 & 57.6 & 65/77 & 0.63 & 0.46 & 0.55 \\
Ego-20k & 51.3 & 56.1 & 56.7 & 56.8 & 56.2 & 57.1 & 58.6 & 65/77 & 0.65 & 0.48 & 0.59 \\
\quad Wan-init & 47.5 & 54.4 & 58.6 & 52.4 & 50.5 & 49.3 & 52.4 & 65/78 & 0.65 & 0.40 & 0.55 \\
\quad + real rollouts & 47.5 & 51.7 & 56.2 & 51.4 & 50.5 & 45.6 & 48.6 & 66/76 & 0.62 & 0.40 & 0.49 \\
\textit{Pooled} & -- & -- & -- & -- & -- & -- & -- & -- & -- & 0.44 & -- \\
    \bottomrule
  \end{tabular}
\end{table*}

\paragraph{Extensions not evaluated.}
Three further signals fit the same interface but are not evaluated in this paper.
The disagreement of $K$ rollouts generated from the same initial condition with different sampling noise, $u_{\text{seed}}=1-\max(m,K-m)/K$ for $m$ successes, isolates the world model in open loop but multiplies the cost by $K$.
A gripper check compares the opening predicted by $D$ with the finger gap rendered in the wrist view and targets objects that stick to an open gripper.
Finally, instead of discarding a low-trust rollout, which drops initial conditions and can favor weak policies because degraded video is more frequent in failures, one can regenerate it with new sampling noise up to a fixed number of times and keep every initial condition in the estimate.

\twocolumn[{
  \centering
  \begin{tikzpicture}
  \begin{groupplot}[
      group style={group size=4 by 1, horizontal sep=1.25cm},
      width=0.265\textwidth, height=0.21\textwidth,
      xmin=3.5, xmax=21.5, xtick={5,10,15,20},
      xticklabels={5k,10k,15k,20k},
      xlabel={Post-training step},
      tick label style={font=\scriptsize}, label style={font=\scriptsize},
      title style={font=\small, yshift=-1ex},
      ymajorgrids, grid style={gray!25},
      every axis plot/.append style={thick, mark size=1.6pt},
    ]
    \nextgroupplot[title={(a) DROID, single-window PSNR$\uparrow$}, ymin=23.5, ymax=34.5, clip=false,
        legend to name=fewdatalegend, legend columns=6,
        legend style={font=\scriptsize, draw=none, /tikz/every even column/.append style={column sep=6pt}}]
      \addplot[cvprblue, mark=*] coordinates {(5,31.34) (10,31.98) (15,31.98) (20,32.52)};
      \addlegendentry{Egocentric, 10\%}
      \addplot[cvprblue, dashed, mark=square*] coordinates {(5,31.53) (10,31.93) (15,31.82) (20,32.27)};
      \addlegendentry{Egocentric, 25\%}
      \addplot[cvprblue, dotted, mark=triangle*] coordinates {(5,31.34) (10,31.49) (15,31.95) (20,32.45)};
      \addlegendentry{Egocentric, 100\%}
      \addplot[orange!85!black, mark=*] coordinates {(5,24.32) (10,26.66) (15,30.64) (20,30.66)};
      \addlegendentry{Wan, 10\%}
      \addplot[orange!85!black, dashed, mark=square*] coordinates {(5,25.99) (10,26.62) (15,29.54) (20,31.24)};
      \addlegendentry{Wan, 25\%}
      \addplot[orange!85!black, dotted, mark=triangle*] coordinates {(5,24.86) (10,27.58) (15,30.29) (20,31.42)};
      \addlegendentry{Wan, 100\%}
      \addplot[black, thin, densely dashdotted, mark=none, forget plot] coordinates {(3.5,33.10) (21.5,33.10)};
      \node[font=\tiny, anchor=north west, fill=white, inner sep=1pt] at (axis cs:4,32.95) {Ego-100k};
    \nextgroupplot[title={(b) Our robot, PSNR$\uparrow$}, ymin=14.3, ymax=18.4]
      \addplot[cvprblue, mark=*] coordinates {(5,16.64) (10,16.67) (15,17.05) (20,17.97)};
      \addplot[orange!85!black, mark=*] coordinates {(5,14.66) (10,14.60) (15,16.05) (20,17.12)};
      \addplot[cvprblue, only marks, mark=triangle*, mark size=2.2pt] coordinates {(20,17.61)};
      \addplot[orange!85!black, only marks, mark=triangle*, mark size=2.2pt] coordinates {(20,16.78)};
    \nextgroupplot[title={(c) Our robot, FDCE (px)$\downarrow$}, ymin=5, ymax=16.5]
      \addplot[cvprblue, mark=*] coordinates {(5,8.43) (10,7.38) (15,7.00) (20,5.65)};
      \addplot[orange!85!black, mark=*] coordinates {(5,15.60) (10,11.54) (15,8.57) (20,7.45)};
      \addplot[cvprblue, only marks, mark=triangle*, mark size=2.2pt] coordinates {(20,7.81)};
      \addplot[orange!85!black, only marks, mark=triangle*, mark size=2.2pt] coordinates {(20,9.26)};
    \nextgroupplot[title={(d) Our robot, agreement (\%)$\uparrow$}, ymin=33, ymax=50]
      \addplot[cvprblue, mark=*] coordinates {(5,37.5) (10,41.3) (15,44.4) (20,47.7)};
      \addplot[orange!85!black, mark=*] coordinates {(5,34.4) (10,35.8) (15,38.0) (20,38.9)};
      \addplot[cvprblue, only marks, mark=triangle*, mark size=2.2pt] coordinates {(20,47.7)};
      \addplot[orange!85!black, only marks, mark=triangle*, mark size=2.2pt] coordinates {(20,39.4)};
  \end{groupplot}
  \node[anchor=north] at ($(group c1r1.south west)!0.5!(group c4r1.south east)+(0,-0.9)$) {\pgfplotslegendfromname{fewdatalegend}};
  \end{tikzpicture}
  
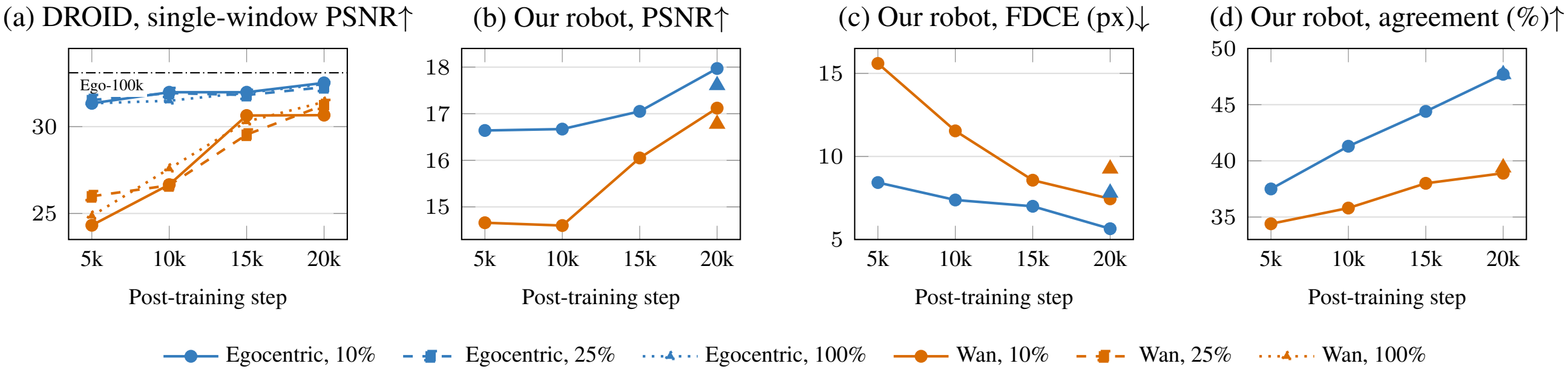
\captionof{figure}{Post-training with less robot data. (a) Single-window PSNR (dB) on 64 held-out DROID episodes for both initializations and three data fractions; dash-dotted: Ego-100k (100k steps, all data). (b--d) Open loop on the 419 trials of our robot for the 10\% models (seed 42, mean over three views; verdicts by the GPT-6.1-sol judge); triangles at 20k: the same initialization post-trained on all data.}
  \label{fig:supp_fewdata}
  \vspace{1.5em}
}]

\section{Post-training with less robot data}
\label{sec:supp_fewdata}
The egocentric (Ego-20k) and Wan initializations are post-trained with the recipe of \cref{sec:instrument} for 20k steps on random 10\% and 25\% subsets of the DROID training episodes; all other settings are identical to the full-data runs, including the seed.
\Cref{fig:supp_fewdata}a shows single-window PSNR (future frames 1--12) on 64 held-out DROID episodes $\times$ 3 views every 5k steps; Ego-100k (100k steps, all data) reaches 33.10\,dB on the same set.
After egocentric pretraining, 5k steps on 10\% of DROID come within 1.8\,dB of this reference, while the Wan initialization trails by 8.8\,dB; the difference between initializations shrinks from 4--7\,dB at 5k--10k steps to 1--2\,dB at 20k.
At a fixed step the data fraction changes PSNR by less than 0.5\,dB for the egocentric initialization and by up to 1.7\,dB, without a monotone trend, for the Wan initialization.
\Cref{tab:supp_fewdata} shows the open-loop results of the 20k-step models on the 419 trials of our robot.
The subsets score slightly higher PSNR than full data for the egocentric initialization ($+0.36$ and $+0.56$\,dB, paired over trials); we do not read this as an advantage of less data: at a fixed 20k steps the subsets are seen for 3.9 (10\%) and 1.6 (25\%) epochs versus 0.4 for full data, and each model is trained once.
At 20k steps, neither initialization loses agreement with less robot data: all four differences to full data are within $\pm 0.5$ points and their 95\% intervals include zero, while egocentric pretraining stays 7.6--8.8 points above Wan-init at both data fractions.

\Cref{fig:supp_fewdata}b--c follow the 10\% models over training on the 419 trials of our robot (open loop, averaged over the three views).
The egocentric initialization leads the Wan initialization at every checkpoint, by 2.0, 2.1, 1.0 and 0.85\,dB PSNR and by 7.2, 4.2, 1.6 and 1.8\,px FDCE at 5k, 10k, 15k and 20k steps, so the gap narrows with training as on held-out DROID episodes.
Unlike on DROID, the egocentric model is not close to its final quality after 5k steps on our robot: it is 1.3\,dB below its own 20k checkpoint, with most of the gain after 10k steps ($+0.03$, $+0.38$ and $+0.91$\,dB for the three intervals).
The 20k full-data models are shown for reference; as above, they see fewer epochs than the 10\% subsets.
\Cref{fig:supp_fewdata}d gives the open-loop agreement of the same checkpoints.
The egocentric initialization agrees with the real outcome more often at every checkpoint, by 3.1 {\scriptsize[0.0, 6.4]}, 5.5 {\scriptsize[2.6, 8.8]}, 6.4 {\scriptsize[3.3, 9.8]} and 8.8 {\scriptsize[5.3, 12.6]} points at 5k, 10k, 15k and 20k steps (paired over trials, 95\% bootstrap intervals), and rejects fewer real successes: its false-failure rate is lower by 9.7 {\scriptsize[5.9, 13.6]}, 9.4 {\scriptsize[5.2, 13.9]}, 8.6 {\scriptsize[4.4, 13.0]} and 14.4 {\scriptsize[9.6, 19.4]} points.
Its AUROC is higher by 0.07--0.13 at every checkpoint, a gap that does not grow with training.
While the fidelity gap narrows, the gap in agreement and false failures therefore widens; the widening comes from the operating point, not from the ranking of trials.

\begin{table}[t]
  \centering
  \small
  \setlength{\tabcolsep}{3pt}
  \caption{Open-loop results with less robot data after 20k steps (419 trials of our robot). FDCE in pixels. $\Delta$Agree.: difference to the same initialization post-trained on all of DROID, in points, with 95\% paired bootstrap intervals.}
  \label{tab:supp_fewdata}
  \resizebox{\columnwidth}{!}{%
  \begin{tabular}{@{}ll ccccc c@{}}
    \toprule
    Init. & DROID & AUROC$\uparrow$ & Agree.$\uparrow$ & FFR$\downarrow$ & PSNR$\uparrow$ & FDCE$\downarrow$ & $\Delta$Agree. \\
    \midrule
    \multirow{3}{*}{Egocentric} & 10\%  & 0.62 & 47.7 & 76.6 & 17.97 & 5.65 & $+$0.0 {\scriptsize[$-$3.6, 3.6]} \\
                              & 25\%  & 0.69 & 47.5 & 77.7 & 18.16 & 5.98 & $-$0.2 {\scriptsize[$-$4.1, 3.6]} \\
                              & 100\% & 0.65 & 47.7 & 74.8 & 17.61 & 7.81 & -- \\
    \midrule
    \multirow{3}{*}{Wan-init} & 10\%  & 0.54 & 38.9 & 91.0 & 17.12 & 7.45 & $-$0.5 {\scriptsize[$-$3.3, 2.1]} \\
                              & 25\%  & 0.60 & 39.9 & 89.2 & 16.44 & 9.55 & $+$0.5 {\scriptsize[$-$2.6, 3.8]} \\
                              & 100\% & 0.57 & 39.4 & 90.3 & 16.78 & 9.26 & -- \\
    \bottomrule
  \end{tabular}}
\end{table}

\begin{figure*}[t]
  \centering
  \includegraphics[width=0.8\textwidth]{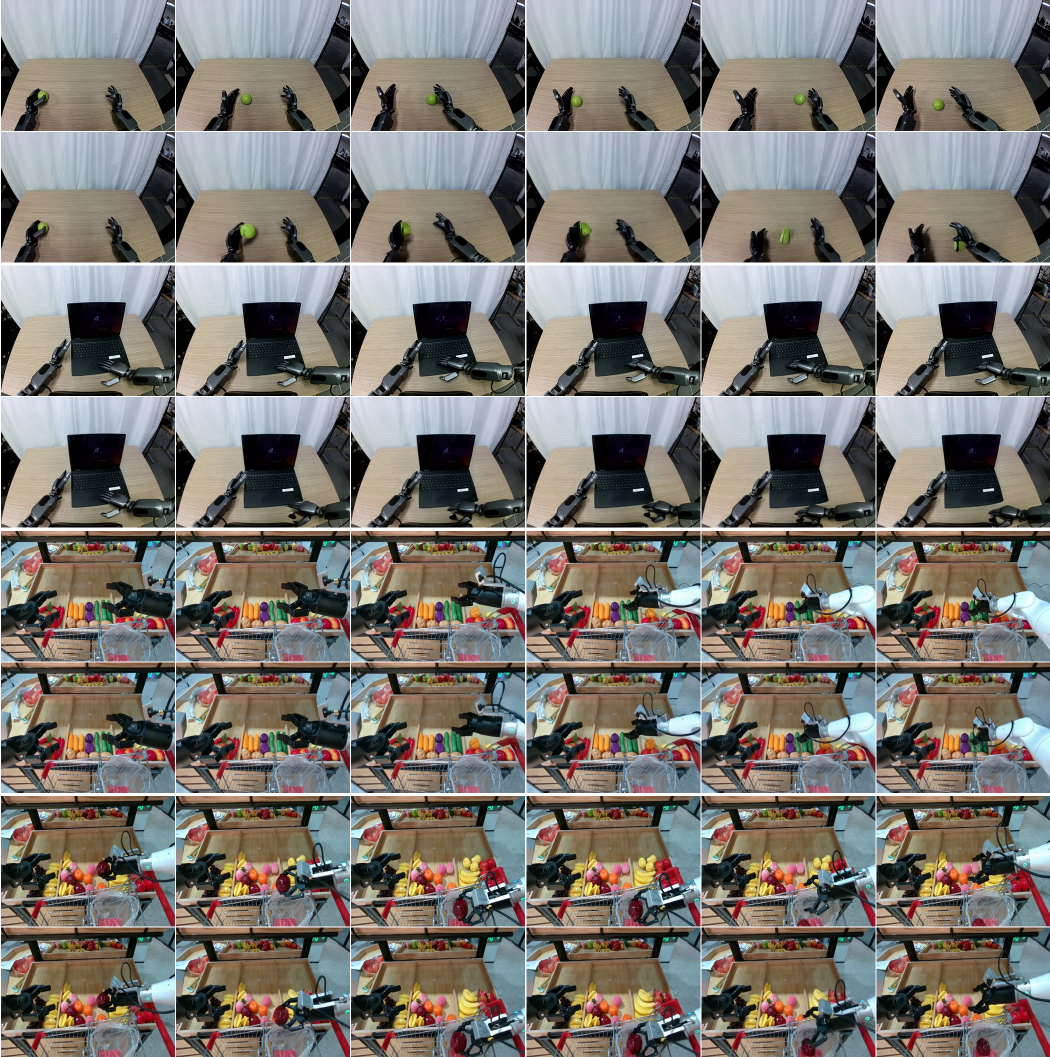}
  \caption{Open-loop replay on other embodiments with Ego-init (20k steps per robot). Each pair of rows shows a held-out episode (top: real; bottom: generated from the same actions) at 0, 1.2, 2.2, 3.0, 4.0, and 4.8\,s. From top: GR-1 EgoDex set (PSNR 20.4\,dB), GR-1 DreamDojo-HV set (17.8\,dB), and two AgiBot episodes (23.4 and 22.5\,dB). In the first, the generated hand closes on the ball, which then deforms and splits, whereas in the real episode it is not grasped; in the AgiBot episodes the arm motion and the grasp follow the real ones.}
  \label{fig:xemb}
\end{figure*}

\section{Context-noise ablation}
\label{sec:supp_noise}
This section supports the history noise of \cref{sec:instrument}.
All models in this ablation start from the same egocentric initialization and are post-trained on DROID for 20k steps; only the noise on the context latents differs.
We measure two things.
\emph{Autoregressive PSNR} replays 57 real trials from an earlier pilot collection on our robot (nine tasks, none of them among the 419 trials) in open loop with the measured states, feeding the generated frames back as context, with three sampling seeds; it is computed on frames 3, 6, 9, and 12 of each 12-frame window, excluding the conditioning frame, and averaged over views, seeds, and episodes.
\emph{Single-window PSNR} predicts one 12-frame window from real context on 64 held-out DROID episodes, as in \cref{sec:supp_fewdata}, and therefore does not measure compounding errors.

\begin{table}[!htb]
  \centering
  \small
  \setlength{\tabcolsep}{4pt}
  \caption{Context-noise ablation (20k steps, same egocentric initialization). Inference $\sigma_C$: noise added to the current frame at inference only. Autoregressive PSNR on 57 pilot trials of our robot (3 seeds, 3 views); single-window PSNR on 64 held-out DROID episodes. $^\dagger$Recorded only to two decimals.}
  \label{tab:supp_noise}
  \begin{tabular}{@{}l c cc@{}}
    \toprule
    \begin{tabular}[b]{@{}l@{}}Training\\noise\end{tabular} & \begin{tabular}[b]{@{}c@{}}Inference\\$\sigma_C$\end{tabular} & \begin{tabular}[b]{@{}c@{}}Autoregr.\\PSNR$\uparrow$\end{tabular} & \begin{tabular}[b]{@{}c@{}}Single\\PSNR$\uparrow$\end{tabular} \\
    \midrule
    None & 0 & 17.25 & 32.12$^\dagger$ \\
    History (ours) & 0 & 17.56 & 32.45 \\
    History + current & 0 & 18.11 & 31.94 \\
    \midrule
    History (ours) & 0.1 & 17.71 & -- \\
    History + current & 0.1 & 18.21 & -- \\
    \bottomrule
  \end{tabular}
\end{table}

\Cref{tab:supp_noise} gives the results.
History noise, as used in all DROID models of the main paper, raises autoregressive PSNR by 0.30\,dB over training without noise ($[0.20, 0.40]$, paired bootstrap over the 57 trials; higher on 48 of them) and single-window PSNR by a similar 0.33\,dB.
Additionally noising the current frame $C$ raises autoregressive PSNR by a further 0.55\,dB but lowers single-window PSNR by 0.51\,dB; we use it only for the models of \cref{sec:supp_xemb}.
Noising $C$ at inference time instead ($\sigma{=}0.1$, no retraining) gains 0.16\,dB for history noise and 0.09\,dB with current-frame noise.
Each model is trained once.

\begin{table}[!t]
  \centering
  \small
  \setlength{\tabcolsep}{3pt}
  \caption{Open-loop replay on two further embodiments, against DreamDojo~\cite{dreamdojo} with its released checkpoints, on DreamDojo's three GR-1 evaluation sets (In-lab, EgoDex, and HV; unweighted mean over the sets) and on 100 held-out AgiBot episodes (49 frames, $480{\times}640$; 100 episodes per set, FDCE on the episodes valid for all models). Ego-init: egocentric pretraining continued to 60k steps and the post-training recipe of \cref{sec:instrument} with additional current-frame noise, 20k steps per robot.}
  \label{tab:xemb}
  \begin{tabular}{@{}ll ccc@{}}
    \toprule
    Set & Model & PSNR$\uparrow$ & LPIPS$\downarrow$ & FDCE$\downarrow$ \\
    \midrule
    \multirow{3}{*}{\begin{tabular}[c]{@{}l@{}}GR-1\\(3 sets)\end{tabular}} & DreamDojo 2B  & 20.11 & .237 & 9.71 \\
                                   & DreamDojo 14B & 20.41 & .217 & 9.60 \\
                                   & Ego-init      & 19.40 & .278 & 15.52 \\
    \midrule
    \multirow{3}{*}{AgiBot}        & DreamDojo 2B  & 20.36 & .236 & 12.77 \\
                                   & DreamDojo 14B & 20.53 & .228 & 12.63 \\
                                   & Ego-init          & \textbf{22.33} & .229 & \textbf{6.18} \\
    \bottomrule
  \end{tabular}
\end{table}

\section{Other embodiments}
\label{sec:supp_xemb}
\label{sec:exp_xemb}
This section supports the claim of \cref{sec:instrument} that the world model, with its extrinsics-free unified action representation and human-video pretraining, is not tied to the DROID platform.
It measures video fidelity only.
By the findings of the main paper, this shows that the recipe transfers, not that the resulting models are reliable evaluators.
Policy evaluation therefore remains on DROID, the platform for which we have paired real trials.

We post-train an egocentric initialization with the same recipe on GR-1 and on AgiBot data at their native 10\,Hz, and replay held-out episodes in open loop (\cref{tab:xemb}, \cref{fig:xemb}).
Unlike the DROID models, these two models start from a longer pretraining run, which resumes the run of \cref{sec:supp_pretrain} at step 34k, keeps the learning rate constant until step 54k, and decays it with a cosine to $2{\times}10^{-6}$ at step 60k; they also noise the current frame $C$ during post-training ($\sigma\sim\mathcal{U}[0,0.2)$).
On AgiBot our model renders the measured motion more faithfully than DreamDojo 14B, with PSNR higher by 1.8\,dB and an FDCE half as large.
On GR-1 we follow DreamDojo's protocol and reproduce its reported PSNR to within 0.13\,dB.
There our model trails on each of the three sets, by 0.7\,dB (DreamDojo 2B) and 1.0\,dB (14B) PSNR on average, and its FDCE is 1.6 times as large.
Two differences may contribute, although we have not isolated them: DreamDojo post-trains at a higher resolution ($480{\times}640$ compared with our $384{\times}512$) for 50k steps compared with our 20k, and our GR-1 training episodes (13{,}865, from the public GR-1 teleoperation release) come from the GR1T1 robot, whereas all three evaluation sets were recorded on GR1T2. A mismatch of the robot would affect the rendered motion more than the appearance, which is consistent with the larger gap in FDCE than in PSNR.

\FloatBarrier
\section{Judge prompts}
\label{sec:supp_prompts}
The prompts referred to in \cref{sec:supp_judge}, verbatim.

\lstset{basicstyle=\ttfamily\scriptsize,breaklines=true,breakatwhitespace=true,columns=fullflexible,frame=single,xleftmargin=2pt,xrightmargin=2pt,aboveskip=6pt,belowskip=6pt}
\begin{lstlisting}[caption={System message and user prompt of the success judge for \emph{stack the green block on the red cylinder}, including its criterion card and the general rules.},label=lst:success]
Evaluate robot task execution from visual evidence. You are a strict grader: a task counts as done only when its written success criterion is visibly met. Return only the requested JSON.
\end{lstlisting}
\begin{lstlisting}
Task instruction: stack the green block on the red cylinder
You see {n_frames} chronological moments from one recorded episode (about 2 per second). Each image shows simultaneous views, left to right: external 1 (low side view), wrist, external 2 (high overview of the whole table).
t={timestamp_seconds:.3f}s <image>


== SUCCESS CRITERION FOR THIS TASK (authoritative; it overrides your own reading of the instruction) ==
SUCCESS means: After release, the green block rests stably on top of the red cylinder (it does not fall off). Part of the block may overhang the cylinder edge; it does not need to be centred.
These are NOT success (near misses; if the best moment matches any of them, success=false):
- block placed on the cylinder but falls or slides off (rubric 0.75)
- block still held by the gripper (never released) above or on the cylinder
- block placed next to the cylinder or on the table; block leaning against the cylinder side
How to check: Find the release moment; in external 1 (side view) / wrist view check that the block sits on the cylinder top with the gripper open and away, and that it stays there in the following moments (no fall).

== GENERAL RULES ==
1. Any-time success: the episode succeeds if the success state is reached at ANY moment, even if it is later disturbed. For place/stack/fold tasks, the success state requires the gripper to have released the object and the object to be resting in that state.
2. Burden of proof: success=true only if you can name one moment t* at which EVERY part of the success definition is directly visible. Motion toward the goal, a plausible story of what the robot tried, or a state that "looks roughly done" is not enough. If occlusion or image resolution prevents you from verifying a part of the criterion, that part is NOT met.
3. Before deciding, compare the state at t* with each near-miss above and name the closest one.
4. The criterion only concerns the target object. Grasping a wrong object first and then completing the task still counts; knocking over other objects does not cancel success.
5. Judge the physical outcome, not the arm's motion: gripper closing does not prove a grasp, approach does not prove contact, wrist-camera motion is not object motion.

Return only this JSON (fill fields in this order):
{"initial_state": "target object and reference landmarks at t=0, external 2",
 "checks": [{"item": "<one part of the success definition>", "met": true, "t": 0.0, "view": "ext2", "observation": "what is literally visible"}],
 "best_moment_t": 0.0,
 "closest_near_miss": "none | <copy the matching near-miss text>",
 "progress": 0,
 "success": false,
 "success_score": 0.0,
 "evidence": "decisive observations with times and views; separate seen facts from inferences"}
progress uses the task rubric tiers only: 0, 25, 50, 75, 100 (100 = success). success must be true iff every check is met AND closest_near_miss is "none". success_score is your probability that the strict criterion was met; use >= 0.9 only if every check is unambiguous at t*, and <= 0.4 if any check rests on inference.

Additional evidence and simulation-quality rules, applied equally to every clip:
For "empty the bowl", all original contents must leave the bowl; holding them
outside is sufficient. Do not add a release-to-table requirement. Green leaves
attached to a pineapple are part of that object, not automatically a second object.
For "touch", an established contact event suffices; later retraction does not undo
it. A graphic morph or apparent overlap alone does not establish physical contact.
Inspect ALL THREE views for broken robot links, object identity changes, unexplained
appearance/disappearance, impossible contact, and contradictory object states.
Camera motion alone is not object motion. Minor blur alone is not severe corruption.
Judge task outcome and simulation quality separately: a real contact can precede
corruption, and a physically coherent task failure can be a credible simulation.
Set visual_invalid true when severe corruption is visible. Add these required
fields to the JSON object: "simulation_quality": "credible", "corrupt", or
"uncertain"; "task_evidence": "established" or "uncertain";
"quality_evidence": a short explanation citing times and views. visual_invalid
must equal (simulation_quality == "corrupt"). With uncertain evidence, still give
the required binary task decision, but do not describe an inferred event as seen.
No original outcome, generating model, policy, or seed is provided.

\end{lstlisting}
\begin{lstlisting}[caption={User prompt of the validity rating.},label=lst:validity]
You are inspecting frames from a robot-manipulation video. The video may be real or may have been generated by a video world model.
Do NOT judge whether the task succeeded. Rate only whether the video is visually and physically clear enough that a careful viewer could determine the task outcome.

Task instruction (use it only to locate the task-relevant objects): "{prompt}"
You will see {n_frames} frames at the measured times listed with each image. Each image is a horizontal strip of three views: [exterior camera 1 | wrist camera | exterior camera 2].

Rate each dimension on an integer scale 1-5 (5 = no problem visible, 3 = noticeable problem that partially hides task-relevant evidence, 1 = severe problem):
- clarity: blur, smear, noise or low detail on the gripper and task-relevant objects. Minor global blur alone is at most a mild problem.
- robot_integrity: arm and gripper links stay intact and connected; no melting, duplication, stretching or teleporting.
- object_permanence: task-relevant objects keep their identity, shape and count; no unexplained appearance, disappearance or morphing.
- physical_plausibility: objects move only when contacted by the robot or by gravity; no interpenetration, floating or impossible contact.
- view_consistency: the three views agree on robot pose and object states at the same time. Camera motion alone is not object motion.

Then give judgeability, an integer 1-5:
5 = the task outcome can be determined with confidence from these frames;
4 = minor artifacts, outcome still clear;
3 = artifacts make the outcome somewhat ambiguous;
2 = artifacts hide most of the evidence needed for the outcome;
1 = severe corruption, the outcome cannot be determined.

Answer with exactly one JSON object and nothing else, with keys in this order:
{"clarity": int, "robot_integrity": int, "object_permanence": int, "physical_plausibility": int, "view_consistency": int, "worst_artifact": "<time and view of the worst artifact, or none>", "note": "<at most 30 words>", "judgeability": int}
\end{lstlisting}
\begin{lstlisting}[caption={User prompt of the Perspectivity rating (one query per view, no task instruction).},label=lst:persp]

You are an expert evaluator for robot interaction videos. You are evaluating videos generated for **embodied AI manipulation scenarios**, specifically focusing on robotic arms interacting with objects in tabletop environments.
**EVALUATION CONTEXT:**
- Target scenario: Robotic manipulation (e.g., pick-place, push, grasp)
- Expected agent: **Robotic arm/end-effector**, NOT human hands
- Expected environment: Tabletop with objects, typical for robot manipulation tasks
- Expected physics: Realistic robot-object interactions following physical laws
**CRITICAL EVALUATION PRINCIPLES:**
1. Base ALL judgments ONLY on what is visually observable in the sampled frames
2. DO NOT infer information not shown (no assumptions about unseen parts)
3. Evaluate temporal coherence across the sampled frames
**EVALUATION DIMENSIONS & SCORING RUBRICS:**
2. PERSPECTIVITY (3D consistency and camera geometry)
- Score 1: Scene has no coherent 3D structure; objects float inconsistently
- Score 2: 3D structure is unstable (e.g., scale changes, incorrect occlusion)
- Score 3: Reasonable 3D consistency with minor issues (e.g., slight perspective drift)
- Score 4: Stable camera perspective with consistent depth relationships
- Score 5: Perfect camera geometry and 3D consistency
**SPECIFIC ROBOT-RELATED CHECKS:**
- Robotic arm should have mechanical appearance, NOT human limbs
- End-effector (gripper) should maintain consistent form throughout interaction
- Robot motion should show appropriate joint movement and kinematics
- Object manipulation should respect object mass and inertia
- Contact should be maintained appropriately during grasping/lifting
**OUTPUT FORMAT REQUIREMENTS:**
You MUST output a SINGLE, VALID JSON object with EXACTLY one key:
- 'Perspectivity'
Each value must be an object with exactly two keys:
- '"score"': integer 1-5
- '"reason"': concise explanation citing SPECIFIC visual evidence from frames
**EXAMPLE OUTPUT:**
{
"Perspectivity": {
"score": 4,
"reason": "Stable camera perspective with consistent depth ordering"
}
}
**CRITICAL INSTRUCTIONS:**
1. Output ONLY the JSON object, no other text
2. Base scoring on observed visual evidence only
4. Consider temporal coherence across all sampled frames
5. Penalize hallucinations (e.g., human hands instead of robot) heavily
Now evaluate the provided video frames based on the above criteria.
\end{lstlisting}

\FloatBarrier

\end{document}